\documentclass[]{bytedance_seed}

\usepackage[toc,header]{appendix}
\usepackage{amsmath,amssymb}
\usepackage{array}
\usepackage{tabularx}
\usepackage{placeins}
\usepackage{pgfplots}
\usepackage{accsupp}
\pgfplotsset{compat=1.18}
\title{ATOM: A Shared Interface for 3D Atomic Geometry in Large Language Models}

\author[1,\dagger]{Keqiang Yan}
\author[1]{Sheng Gong}
\author[1]{Menghang Wang}
\author[1,\dagger]{Wen Yan}

\affiliation[1]{ByteDance Seed}

\contribution[\dagger]{Corresponding authors}

\abstract{
We introduce ATOM (Atomic Tokenization of Matter), a simple and versatile extension that enables a pretrained large language model to process three-dimensional atomic coordinates directly alongside text.
ATOM represents each atom with a single element token and uses the model's existing rotary position embeddings to encode its location in space.
Differences in rotary positions encode interatomic displacements, while a structure-aware mask allows bidirectional attention within each structure and preserves autoregressive text generation.
This design requires no separate geometric encoder and preserves the backbone's Transformer layer architecture.
We demonstrate the efficiency and versatility of ATOM by fine-tuning Qwen3.8-27B across molecules, proteins, and crystals.
Compared with fine-tuning on coordinates written as text, ATOM may reduce training cost.
Compared with specialized scientific models, ATOM may approach comparable accuracy.
}

\date{\today}
\correspondence{Keqiang Yan (\email{keqiang.yan@bytedance.com}), Wen Yan (\email{wen.yan@bytedance.com})}

\begin{document}
\maketitle

% \newpage
% \tableofcontents
% \newpage

\section{Introduction}
\label{sec:intro}

\begin{figure}[t!]
    \centering
    \includegraphics[width=\textwidth]{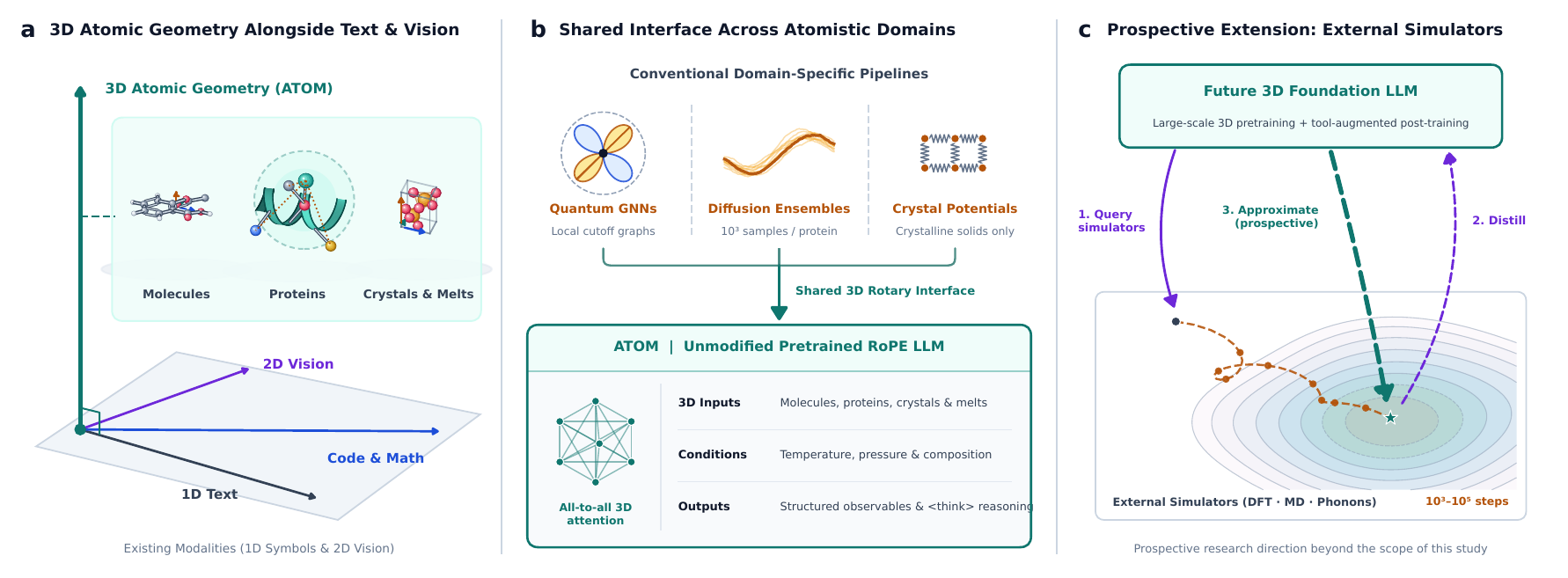}
    \caption{\textbf{A shared geometric interface for atomistic prediction.}
    \textbf{a,} ATOM represents atomic species as tokens and encodes interatomic displacements through differences in rotary positions.
    \textbf{b,} The same language model architecture accepts molecular, protein, and crystal structures alongside task descriptions and experimental conditions.
    \textbf{c,} The proposed use of external simulators is a research prospect, not an experiment in this study (\Cref{subsec:horizons}).}
    \label{fig:hero}
\end{figure}

How does the arrangement of atoms give rise to the properties of matter?
Across chemistry, biology, and materials science, a common starting point is to specify which atoms are present and where they lie in three-dimensional space.
For crystals, lattice vectors also describe how the structure repeats.
Geometric graph neural networks, for example, learn from the local environments of atoms to predict molecular and crystal properties~\citep{gasteiger2021gemnet,yan2022matformer}.

A structure alone, however, does not specify the scientific question.
To ask how a mutation affects protein stability, we must identify the substitution and the reference protein against which to measure the change in folding free energy.
To ask which form of silica is stable, we must specify the temperature and pressure at which to compare candidate structures.
The first question calls for a numerical difference, the second for a choice among alternatives.

Language offers a common way to express these questions, their conditions, and the form an answer should take.
Extending a large language model (LLM) to accept atomic structures directly alongside text and images, as illustrated in \Cref{fig:hero}a, allows three-dimensional coordinates and language to function together.
We ask whether a pretrained LLM can process both the scientific question and atomic coordinates through its existing attention layers, without a separate geometric encoder.
We then ask whether the same model weights can serve these different tasks.

The simplest way to include geometry in a prompt is to write Cartesian coordinates or crystallographic files as text~\citep{antunes2024crystallm}.
Even a single atom, written as \texttt{C -1.248 0.512 3.104}, occupies multiple tokens, and the model must infer spatial relationships from strings of digits.
These extra tokens are particularly costly for large proteins and prompts containing several structures.
Alternatives include dedicated crystal tokenizations~\citep{yan2024mat2seq}, scientific grammars with discretized spatial relations~\citep{li2026logos}, and learned projections between an LLM and external atomistic encoders and decoders~\citep{li20243dmolm,edamadaka2026alm}.

Rather than discretizing geometry or adding external encoders, we build on work that encodes continuous coordinates directly in attention.
Euclidean Fast Attention~\citep{frank2026efa} and SpaceFormer~\citep{lu2025spaceformer} adapt rotary encodings to three-dimensional geometry, while InertialAR~\citep{li2026inertialar} combines inertial frames with geometric rotary embeddings for molecular generation.
Our focus is on interleaving such geometric representations with text in a pretrained decoder, enabling coordinates and language to operate through a single interface across scientific domains.

We introduce ATOM (\emph{Atomic Tokenization of Matter}), a simple method for integrating three-dimensional atomic coordinates directly into a pretrained LLM.
Each atom is assigned a single token identifying its element and a continuous rotary position encoding its spatial location (\Cref{fig:hero}a).
The key observation is that rotary position embeddings (RoPE)~\citep{su2024roformer,wang2024qwen2vl,li2025inertialtransformer} modulate attention through differences in position.
ATOM supplies each atom's scaled Cartesian coordinates as its rotary position and adds a common offset to place the structure between spans of text.
When two atoms in the same frame attend to each other, this offset cancels, leaving their relative position proportional to their physical displacement.
This construction accommodates either a deterministic, chirality-preserving canonical frame or data augmentation over rotations and atom permutations.

Within each full-attention layer, atoms in the same structure attend to one another bidirectionally, while the model generates its answer one token at a time, as shown in \Cref{fig:hero}b.
ATOM adapts the element token embeddings, rotary positions, and attention mask while preserving the backbone's Transformer layer architecture~\citep{vaswani2017attention}.
The model uses its existing vocabulary head to generate numbers, phase labels, or lists of properties in response to structured instructions.
In our evaluation, these instructions follow prepared query templates and fixed JSON schemas, illustrated by the protein mutation and silica phase examples in \Cref{app:prompt_examples}.

We evaluate ATOM by post-training \texttt{Qwen3.8-27B}, separating the effects of sharing an interface from those of sharing model weights.
First, we test the same interface across three domain-specific checkpoints.
The molecular and phase specialists start from the base model, whereas the protein specialist starts from the molecular checkpoint.
On PubChemQC~\citep{nakata2017pubchemqc}, the molecular specialist has higher total-energy error than both energy-only AllScAIP~\citep{qu2026allscaip} and multitask GemNet-OC~\citep{gasteiger2022gemnetoc}.
On protein variants with single or double substitutions, the protein specialist predicts stability changes with lower observed error than estimates from archived BioEmu ensembles~\citep{lewis2025bioemu}.
For absolute folding free energies, combining predictions from three input views yields an error close to that of BioEmu without test-time conformational sampling.
The phase specialist is trained on crystal structures paired with experimental and assessed thermodynamic data, without phonon calculations or molecular dynamics trajectories.
On held-out silicates, its vibrational entropy error is close to that of uncalibrated thermodynamic interatomic potentials (TIP)~\citep{tip2026phase}, while its bulk modulus and reaction free-energy errors are higher.

To measure the practical cost of representing geometry, we compare ATOM with fine-tuning on the same structures written as Cartesian coordinate strings.
ATOM uses fewer training GPU-hours per step in all three domains, with the largest savings on untrimmed all-atom proteins.
Under comparable training budgets, ATOM achieves lower observed errors on the molecular energy and protein stability test sets, as well as on the silicate reaction validation set.

Finally, we evaluate a single checkpoint trained jointly across all three domains alongside general language tasks.
Relative to the specialists, this unified checkpoint has lower error on held-out silicate reaction free energies, but higher errors on molecular energies and protein folding free energies.
It also classifies fewer unseen silica state points correctly.
Compared with the pretrained language model, the largest declines on our general benchmarks occur in mathematics and coding.
Thus, the same geometric interface supports both specialized and joint training, while the benefits of sharing weights vary by task.

\section{Method}
\label{sec:approach}

\begin{figure}[t!]
    \centering
    \includegraphics[width=\textwidth]{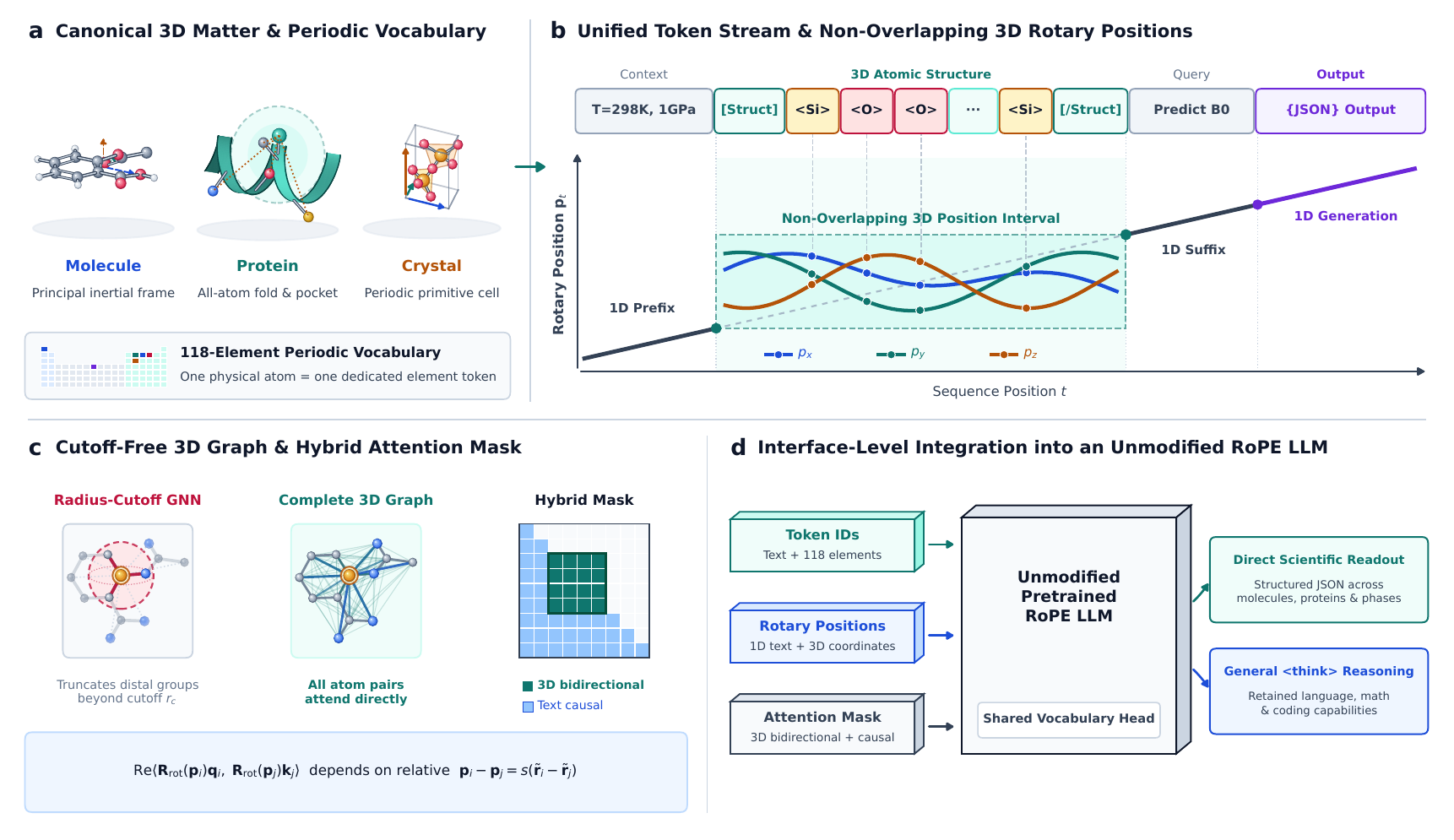}
    \caption{Overview of the ATOM interface for a pretrained RoPE language model.
    (a) Native 118-element periodic vocabulary and chirality-preserving reference frames ($\det \mathbf{U} = +1$) across molecules, all-atom proteins, and crystal cells.
    (b) Interleaved 1D text and 3D atomic stream routing scaled coordinates into non-overlapping 3D rotary position intervals.
    (c) Hybrid attention mask combining intra-structure bidirectional all-to-all coupling with causal autoregressive text decoding.
    (d) Direct integration into Qwen3.8-27B without external graph encoders, coordinate perceptrons, or task-specific scalar heads.}
    \label{fig:arch}
\end{figure}

Our goal is to integrate heterogeneous 3D atomistic systems---molecules, all-atom proteins, and periodic crystals---into a pretrained RoPE language model while leaving its Transformer layer architecture and text and image processing pathways unmodified (\Cref{fig:arch}d).
Rather than attaching external graph encoders, coordinate perceptrons, or task-specific regression heads, ATOM operates strictly through the three native input interfaces already exposed by a RoPE language model---token IDs, rotary position coordinates, and attention masks---allowing a single backbone to unify 3D atomic geometry, experimental conditions, and symbolic reasoning under standard next-token cross-entropy.
We decouple this core 3D attention interface (\Cref{subsec:core_method}) from how rotational and permutation symmetries are handled via deterministic canonicalization or group data augmentation (\Cref{subsec:symmetry_analysis}).

\subsection{Native 3D Interface for Pretrained RoPE Language Models}
\label{subsec:core_method}

Consider any finite or periodic atomistic system $S = (\mathbf{Z}, \mathbf{R}, \mathbf{L})$ specified by atomic numbers $\mathbf{Z} = (Z_1, \dots, Z_N) \in \{1, \dots, 118\}^N$, Cartesian coordinates $\mathbf{R} = [\mathbf{r}_1, \dots, \mathbf{r}_N]^\top \in \mathbb{R}^{N \times 3}$ in~\AA, and an optional periodic lattice $\mathbf{L} = [\mathbf{a}_1, \mathbf{a}_2, \mathbf{a}_3]^\top \in \mathbb{R}^{3 \times 3}$.
Serializing $S$ as byte-pair-encoded coordinate text, denoted \texttt{Text3D}, fragments each atom into $12$\textendash$23$ punctuation and digit tokens, splitting atomic identity from spatial coordinates and inflating macromolecular context lengths by over an order of magnitude.
ATOM instead maps each element $Z \in \{1, \dots, 118\}$ to one dedicated periodic token $v_Z$ in the reserved vocabulary tail, as illustrated in \Cref{fig:arch}a, initializing its input and output embeddings as the normalized mean of the pretrained IUPAC symbol and English element-name embeddings scaled to the pretrained embedding RMS norm, and falling back to the mean of subword pieces when a symbol or name splits into multiple tokens.
Bracketed by structural delimiters, each serialized atom occurrence enters the Transformer as a single token regardless of coordinate precision, compressing the atom span and its two delimiters to $N + 2$ tokens---excluding any optional prompt metadata header---while inheriting chemical priors from language pretraining.
Repeated pocket atoms and expanded crystal supercells each contribute one token per serialized occurrence, accompanied by prompt lattice metadata for periodic crystals.
Full self-attention remains quadratic in serialized sequence length $O(L^2)$; the training and inference savings arise from reducing $L$ by a large constant factor per atom rather than changing asymptotic attention complexity.

Given local Cartesian coordinates $\tilde{\mathbf{R}} = [\tilde{\mathbf{r}}_1, \dots, \tilde{\mathbf{r}}_N]^\top \in \mathbb{R}^{N \times 3}$, either in the input frame or aligned to a reference frame as described in \Cref{subsec:symmetry_analysis}, ATOM interleaves 3D structure blocks with 1D text inside a single sequence, as shown in \Cref{fig:arch}b.
Prefix text tokens advance along the 3D rotary diagonal $[p, p, p]^\top$ in unit steps up to $p_0 - 1$.
At integer rotary offset $p_0 \in \mathbb{Z}_{\ge 0}$, atomic coordinates scaled by $s = 12.0~\text{\normalfont\AA}^{-1}$---mapping $1.2$\textendash$1.8~\text{\normalfont\AA}$ covalent bond lengths into well-resolved rotary wavelengths, evaluated jointly with axis ordering in \Cref{app:mol_ablation}---are shifted into a non-overlapping nonnegative interval by $R_{\min} = \max(0, -\min_{i,\alpha} s\tilde{r}_{i,\alpha}) \ge 0$:
\begin{equation}
    \mathbf{p}_{\text{atom}, i} = (p_0 + R_{\min})\mathbf{1}_3 + s\tilde{\mathbf{r}}_i, \qquad p_{\text{suffix}} = \lfloor \max_{i,\alpha} p_{\text{atom},i,\alpha} \rfloor + 1.
    \label{eq:phase_routing}
\end{equation}
All reported ATOM runs evaluate \Cref{eq:phase_routing} directly in FP32 continuous coordinates, whereas discrete-index M-RoPE implementations quantize positions to integer lattice steps with spacing $1/s \approx 0.083~\text{\normalfont\AA}$ at $s = 12.0~\text{\normalfont\AA}^{-1}$.
Subsequent text and generated tokens resume unit steps along $[p, p, p]^\top$ from $p_{\text{suffix}}$, while separated spans sharing a physical reference frame, such as a wild-type protein and its mutated pocket, reuse a shared bounding interval reserved at the first span.
By construction, $\min_{\alpha} p_{\text{atom},i,\alpha} \ge p_0 > p_0 - 1$ and $p_{\text{suffix}} > \max_{i,\alpha} p_{\text{atom},i,\alpha}$, ensuring disjoint position intervals between text and atomic spans with positive causal offsets for suffix tokens.
These disjoint coordinate intervals prevent index collisions, although rotary angles remain periodic modulo $2\pi$ at each frequency.
Subtracting continuous positions in \Cref{eq:phase_routing} for any atom pair $(i, j)$ in a shared frame cancels both global translations of $\tilde{\mathbf{R}}$ and the block offset $(p_0 + R_{\min})\mathbf{1}_3$ algebraically, leaving $\mathbf{p}_{\text{atom}, i} - \mathbf{p}_{\text{atom}, j} = s(\tilde{\mathbf{r}}_i - \tilde{\mathbf{r}}_j) \equiv s\Delta\tilde{\mathbf{r}}_{ij}$; under complex rotary modulation $(\mathbf{R}_{\text{rot}}(\mathbf{p})\mathbf{q}_i)_m = q_{i,m}\exp(\mathrm{i}\,\boldsymbol{\omega}_m \cdot \mathbf{p})$ on paired rotary channels $\mathbf{q}_i, \mathbf{k}_j \in \mathbb{C}^{d_{\text{rot}}/2}$ and Hermitian inner product $\langle \mathbf{a}, \mathbf{b}\rangle = \sum_m a_m b_m^*$, standard 3D-RoPE self-attention~\citep{su2024roformer,wang2024qwen2vl,frank2026efa,lu2025spaceformer,li2025inertialtransformer} with spatial frequencies $\{\boldsymbol{\omega}_m\}_{m=1}^{d_{\text{rot}}/2}$ evaluates a translation-invariant relative-displacement kernel:
\begin{equation}
    \operatorname{Re}\big\langle \mathbf{R}_{\text{rot}}(\mathbf{p}_{\text{atom}, i})\mathbf{q}_i,\; \mathbf{R}_{\text{rot}}(\mathbf{p}_{\text{atom}, j})\mathbf{k}_j \big\rangle
    \;=\; \operatorname{Re}\!\sum_{m=1}^{d_{\text{rot}}/2} q_{i,m}\, k_{j,m}^* \, \exp\!\big(\mathrm{i}\, s\,\boldsymbol{\omega}_m \cdot \Delta\tilde{\mathbf{r}}_{ij}\big)
    \;=\; \mathcal{K}\!\left(\mathbf{q}_i, \mathbf{k}_j,\, s\Delta\tilde{\mathbf{r}}_{ij}\right),
    \label{eq:rope_isomorphism}
\end{equation}
with unrotated head dimensions contributing an additive position-independent term.
Pairing \Cref{eq:rope_isomorphism} with the hybrid attention mask $M_{t\tau} = \mathbb{I}\big((\tau \le t) \lor (b_t = b_\tau \ge 0)\big)$ over sequence indices $t, \tau \in \{0, \dots, L - 1\}$ and structure block IDs $b_t$ ($b_t = -1$ on text tokens; \Cref{fig:arch}c) couples all $N$ atoms bidirectionally without radius cutoffs in a single rotary layer while preserving causal masking and KV-cache compatibility for autoregressive text generation.

We instantiate ATOM on the pretrained \texttt{Qwen3.8-27B}~\citep{qwen2026qwen38} hybrid linear/full-attention backbone~\citep{yang2025gateddeltanet}, where $16$ 3D-RoPE full-attention layers perform all-to-all geometric coupling and $48$ RoPE-free Gated DeltaNet layers aggregate sequential and chemical context, as shown in \Cref{fig:arch}d.
During distributed BF16 training~\citep{wang2023zeroplusplus}, rotary phases, state recurrences, and globally normalized token-weighted cross-entropy remain in FP32, as detailed in \Cref{app:training_protocol}.
To prevent trivial 1D text shortcuts, we omit redundant symbolic identifiers---including SMILES, full FASTA sequences on 3D views, and mineral names---whenever 3D structures are supplied, and verify continuous 3D coordinate reliance on the locked Stage~II specialist in \Cref{app:forensics}.
Across the training domains summarized in \Cref{tab:corpus}, 3D prompts pair atomic structures with structured task metadata and domain-appropriate conditions, including $T$, $P$, and bulk compositions in condensed-matter queries, chemical formulas, explicit mutation definitions relative to the reference structure, and a crystal \texttt{[Structure]} header carrying the cell matrix and periodic boundary flags in \Cref{app:phase_protocol}, supplemented by sequence-only views in multi-view protein evaluation.

\subsection{Symmetry Realization: Deterministic Canonicalization versus Data Augmentation}
\label{subsec:symmetry_analysis}

\textbf{Intrinsic Attention Symmetries and Remaining Degrees of Freedom.}
While \Cref{eq:rope_isomorphism} provides exact translation invariance inside rotary attention, atomistic modeling must also account for proper rigid-body rotations $\mathbf{Q} \in \mathrm{SO}(3)$ with $\det \mathbf{Q} = +1$ that preserve molecular and macromolecular chirality, intra-structure atom permutations $\pi \in S_N$, and periodic cell choices in crystals.
In an idealized continuous-coordinate pure full-attention Transformer stack, aligning a single non-degenerate block to a deterministic right-handed frame yields the following idealized properties:

\textbf{Proposition 1 (Idealized Invariances of Continuous Pure 3D-RoPE Blocks).}
\emph{Consider a single finite structure block $S = (\mathbf{Z}, \mathbf{R}, \varnothing)$ centered in exact real arithmetic using positive normalized atom-attached weights $w_i > 0$ that permute with the atoms and projected onto its right-handed principal inertia frame $\mathbf{U} = [\mathbf{u}_1, \mathbf{u}_2, \mathbf{u}_3] \in \mathrm{SO}(3)$, with distinct principal moments $\lambda_1 < \lambda_2 < \lambda_3$, axes $\mathbf{u}_1, \mathbf{u}_2$ oriented so their non-zero unique maximum-magnitude centered projections are positive, and $\mathbf{u}_3 = \mathbf{u}_1 \times \mathbf{u}_2$, interleaved between fixed prefix text ($0, \dots, p_0 - 1$) and causal suffix text ($p_{\text{suffix}}, p_{\text{suffix}} + 1, \dots$) inside a stack of continuous bidirectional 3D-RoPE self-attention layers (\Cref{eq:phase_routing,eq:rope_isomorphism}), token-wise feed-forward networks, and layer normalizations.
Then: (i) output logits on all suffix tokens are invariant to global translations $\mathbf{b} \in \mathbb{R}^3$ of atomic coordinates, and invariant to any common integer shift $\Delta \in \mathbb{Z}$ applied simultaneously to all prefix, atomic, and suffix positions with tokens and mask fixed, whereas shifting $p_0$ alone cancels in atom--atom and suffix--atom differences while shifting atom--prefix differences $p_0 - t$; (ii) output logits are invariant to proper rotations $\mathbf{Q} \in \mathrm{SO}(3)$, while the canonical frame preserves orientation and maps non-superimposable enantiomers to distinct canonical coordinates under improper reflections with $\det \mathbf{Q} = -1$, permitting---though not by itself guaranteeing---chiral discrimination in downstream logits; and (iii) output logits on all suffix tokens are strictly invariant to any intra-block atom permutation $\pi \in S_N$, as proved in \Cref{app:symmetry_proof}.}

In practical LLM executions, three distinct layers must be separated: (a) Proposition~1 describes the idealized continuous pure-attention operator on a single non-degenerate block; (b) canonicalizer preprocessing checks verify token-sequence and floating-point rotary-position stability up to stated numerical tolerances near symmetry or eigensolver tie boundaries; and (c) empirical model-inference checks measure actual prediction drift in hybrid backbones such as \texttt{Qwen3.8-27B}, where $48$ Gated DeltaNet layers apply 1D causal convolutions and state recurrences that depend on intra-block token order $1 \to N$, while sequential rotary intervals $[p_0^{(1)}, p_{\text{suffix}}^{(1)}) < [p_0^{(2)}, p_{\text{suffix}}^{(2)})$ break exchange symmetry across multiple structures.
Within the ATOM interface, rotational, supercell, and permutation symmetries can be approached through two complementary paradigms: \emph{deterministic canonicalization} at the input boundary, or \emph{symmetry and supercell augmentation} during training.

\textbf{Option A: Deterministic Canonicalization for Sample-Efficient Post-Training.}
When adapting a text-pretrained LLM under a compact post-training budget of $1$\textendash$6$ epochs, deterministic canonicalization collapses $\mathrm{SO}(3)$, cell, and $S_N$ equivalences at the input boundary without extra training steps, as shown in \Cref{fig:arch}a.
For finite molecules, coordinates subtract a weighted centroid $\bar{\mathbf{r}}$ and project onto sign-disambiguated right-handed principal inertia axes $\tilde{\mathbf{r}}_i = \mathbf{U}^\top(\mathbf{r}_i - \bar{\mathbf{r}})$ with $\mathbf{u}_3 = \mathbf{u}_1 \times \mathbf{u}_2$, resolving symmetric-top inertia-moment ties $|\lambda_a - \lambda_b| \le \varepsilon$ in $\text{\AA}^2$ via deterministic atomic and pairwise projection ranking and anchoring Klein $V_4$ signs on global maximum-magnitude coordinates, as detailed in \Cref{app:mol_ablation,app:compiler}.
The Stage~I molecular specialist uses atomic-mass weights, whereas the unified \texttt{CC-DFS-3D} canonicalizer uses uniform atom weights for both the centroid and inertia tensor.
Proteins and local $6.0~\text{\AA}$ mutation pockets align jointly to the wild-type backbone inertia frame.
Periodic crystals apply non-idealizing \texttt{Spglib}~\citep{togo2018spglib} and Niggli reduction to a unique right-handed lower-triangular row-vector lattice matrix with $\det \mathbf{L}_{\text{std}} > 0$, whose column transpose $\mathbf{L}_{\text{std}}^\top$ follows the IUCr upper-triangular convention while preserving high-pressure lattice strain.
For atom ordering, domain-specific models in Stages~I\textendash III pair these canonical frames with standard dataset conventions---native \texttt{PubChemQC} SDF traversal order, covalent $\text{N}\to\text{C}$ residue-atom order in \texttt{PDB}/\texttt{AFDB}, and standardized crystal cells with phase-label anonymization across multi-crystal inputs.
To enforce deterministic canonical ordering on arbitrary raw $(\mathbf{Z}, \mathbf{R}, \mathbf{L})$ inputs in the single multi-domain model of \Cref{subsec:stage4_unify}, \texttt{Unified ATOM-27B} applies gap-clustered 3D covalent-graph traversal \texttt{CC-DFS-3D} for molecules, coupled wild-type backbone ordering \texttt{PC-Seq-3D} for folded, unfolded, and pocket protein spans, and non-idealized \texttt{Mat2Seq}~\citep{yan2024mat2seq} Wyckoff and fractional ordering for crystals, as specified in \Cref{app:compiler}.
For periodic crystals, we pair this ordering with boundary-stabilized $6.0~\text{\AA}$ supercell expansion using $n_d = \max(1, \lceil 6.0~\text{\AA}/\|\mathbf{a}_d\|_2\rceil)$, lifted to $2\times 2\times 2$ whenever $N_{\text{prim}}=1$ and $(n_1,n_2,n_3)=(1,1,1)$, so no single-atom primitive cell reduces to an isolated single-token site in cutoff-free 3D-RoPE.
This per-axis rule guarantees supercell edge lengths of at least $6.0~\text{\AA}$ and at least two serialized sites, although anisotropic single-atom cells with only one or two axes below $6.0~\text{\AA}$ yield collinear or coplanar replicas and highly skewed cells can still have periodic images closer than $6.0~\text{\AA}$.

\textbf{Option B: Data Augmentation and Trajectory-Continuity Considerations.}
Because ATOM imposes no hard-coded canonicalization inside the Transformer weights, an alternative strategy is to train under stochastic $\mathrm{SO}(3)$ rotations, $S_N$ permutations, and supercell tilings so the backbone learns approximate structural invariance from data~\citep{abramson2024alphafold3}.
While deterministic canonicalization is practical under limited post-training budgets, any rule that selects a unique frame and discrete atom order per snapshot can jump discontinuously along physical trajectories when atomic displacements cross an inertia-eigenvalue tie, covalent-radius threshold, or unit-cell boundary.
At the same time, naive per-frame augmentation does not automatically guarantee smooth trajectories either: independent rotations across frames disrupt cross-frame orientation alignment, independent permutations break persistent atom indexing, and per-frame centering $\bar{\mathbf{r}}$ shifts every atom's rotary position whenever any single atom moves, while $R_{\min}$ also shifts whenever the global minimum coordinate changes.
Supporting continuous long-horizon trajectory modeling inside ATOM would therefore require persistent atom indexing paired with a trajectory-shared reference frame and position offset rule, which remains an untested direction for future work (\Cref{sec:limitations}).

\begin{table}[htbp]
    \centering
    \caption{Multi-domain data architecture of ATOM across three physical regimes and general-reasoning replay.
    Train--test isolation is enforced via connectivity and compound-identity exclusion on PubChemQC (\texttt{Clean-1000}), thresholded MMseqs2 hit exclusion across labeled stability and auxiliary conformational pools on proteins, target-phase and melt-lineage exclusion on condensed-matter equilibria, and exact normalized prompt/stem deduplication against held-out general benchmarks (\Cref{sec:verification,app:protocols}).}
    \label{tab:corpus}
    \resizebox{\textwidth}{!}{%
    \begin{tabular}{lllr}
        \toprule
        \textbf{Domain Pool} & \textbf{Primary Open Sources} & \textbf{Target Observables and Tasks} & \textbf{Split Hygiene Protocol} \\
        \midrule
        1. Quantum Molecules & PubChemQC B3LYP 3D~\citep{nakata2017pubchemqc,nakata2023pubchemqcpm6} ($10.28\text{M}$ mol.) & HOMO, LUMO, Gap, $E_{\text{res}}/N$ ($\to E_{\text{total}}$), Dipole norm & SMILES / CID excluded (\texttt{Clean-1000}) \\
        2. Protein Stability & MegaScale~\citep{tsuboyama2023megascale}, curated stability studies~\citep{stourac2021fireprotdb,musil2026fireprotdb2}, AFDB~\citep{jumper2021alphafold,bertoni2026afdb}, BioEmu~\citep{lewis2025bioemu,lewis2025bioemuzenodo}, MD/PDB~\citep{wwpdb2019archive} & $\Delta G$, $\Delta\Delta G$, $6.0~\text{\AA}$ pocket \& conformers & MMseqs2~\citep{steinegger2017mmseqs2} threshold-hit exclusion \\
        3. Phase Equilibria & HP ds62~\citep{holland2011ds62,hp2012ds62}, SLB2024~\citep{stixrude2024slb}, COD~\citep{grazulis2012cod}, MC3D~\citep{huber2026mc3d}, publicly available calorimetry tables, petrology compilations~\citep{hirschmann2008lepr,nielsen2015traceds,ghiorso2015rhyolitemelts,ghiorso2002pmelts} & $C_p, S_{298}, B_0, V, \Delta G_{\text{rxn}}$ + melt/mineral compositions & Disjoint crystal / reaction / lineage \\
        4. General Replay & Disjoint math, code, QA \& \texttt{<think>} exemplars & \texttt{<think>} derivations, code \& instructions & Exact normalized prompt/stem filter \\
        \bottomrule
    \end{tabular}%
    }
\end{table}

\section{Experiments}
\label{sec:verification}

\begin{figure}[htbp]
    \centering
    \includegraphics[width=\textwidth]{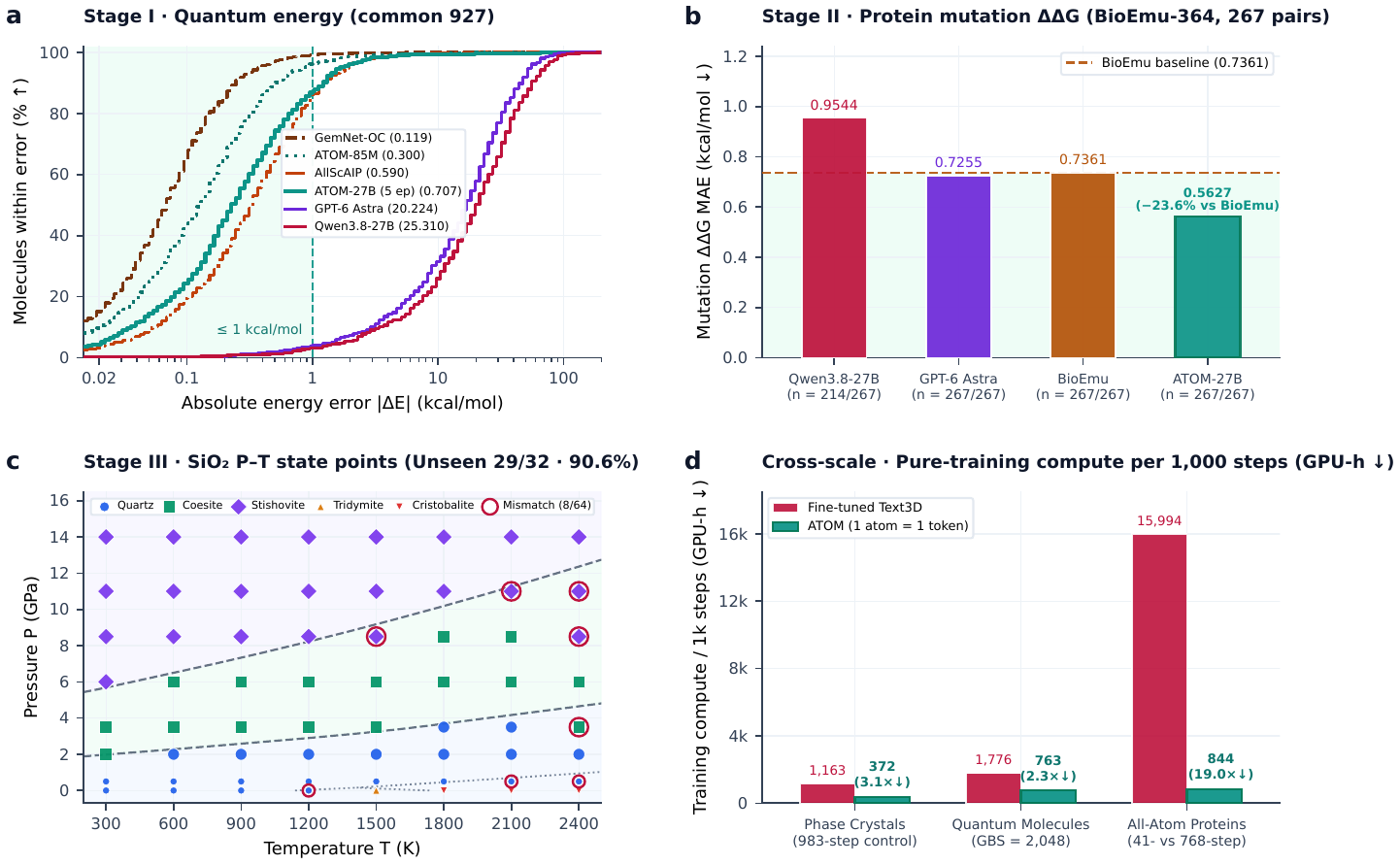}
    \caption{Performance overview across quantum chemistry, protein stability, condensed-matter phase equilibria, and training compute efficiency.
    (a) Energy-error ECDFs on the same 927 common-valid molecules from the Clean-1000 panel, using the five-epoch ATOM-27B checkpoint also reported in \Cref{tab:quantum}; legend values are common-support MAEs, not full-panel MAEs.
    (b) Stage~II 267-pair direct mutation stability $\Delta\Delta G$ MAE on BioEmu-Test-364 under pure primary prompts with valid counts indicated per method (Qwen3.8-27B $214/267$, GPT-6 Astra $267/267$, BioEmu $267/267$, and single-pass ATOM-27B $267/267$).
    (c) Stage~III single-pass ATOM-27B state-point predictions across the 64-point five-polymorph $\text{SiO}_2$ pressure--temperature phase diagram up to $2{,}400$~K overlaid on Holland--Powell thermodynamic boundaries (29/32 exact on unseen $(T,P)$ state points; 56/64 overall).
    (d) Cross-scale pure-training compute cost in GPU-hours per 1,000 optimizer steps across phase crystals (983-step control), quantum molecules (first 3,000 steps at $\text{GBS}=2{,}048$), and all-atom proteins (41 budget-capped Text3D steps vs.\ 768 ATOM steps) for fine-tuned coordinate-string Text3D versus one-atom-one-token ATOM.}
    \label{fig:perf_overview}
\end{figure}

Because quantum chemistry, protein folding thermodynamics, condensed-matter phase equilibria, and general language reasoning employ distinct physical units, split criteria, and domain baselines, we evaluate each regime separately under its domain protocol rather than aggregating heterogeneous tasks into a composite score.
Bounded by post-training GPU resources, our experiments focus on fixed-protocol evaluations across these three representative scientific regimes plus general-reasoning retention rather than multi-seed or pretraining-scale sweeps.
Across our five experimental subsections, \Cref{fig:perf_overview} summarizes held-out quantum error distributions, experimental protein mutation stability, silica $P\text{--}T$ phase predictions, and cross-scale pure-training compute efficiency; \Cref{tab:quantum,tab:protein,tab:phase_main,tab:duel_text3d,tab:unified,tab:invariance_duel,tab:retention_think} report domain benchmarks, controlled coordinate-text comparisons, multi-domain consolidation, symmetry verifications, and general-reasoning evaluations; and \Cref{fig:token_cost} compares inference-token accounting across the $1{,}818$ matched Stage~I\textendash III benchmark queries.
For aligned comparison across symbolic language models, both open-weight \texttt{Qwen3.8-27B} under \texttt{xhigh} thinking and \mbox{\texttt{GPT-6 Astra}} under \texttt{high} thinking with external tools disabled use a $128{,}000$-token output budget and receive identical prompts containing exact 3D coordinates, lattice parameters where applicable, and physical reference definitions.
Following standard domain practice~\citep{gasteiger2021gemnet,lewis2025bioemu,tip2026phase}, we report mean absolute error (MAE), Pearson ($r$) and Spearman ($\rho$) correlations where established, exact accuracy for phase-field classification, and the fraction of predictions within a specified error threshold (EwT).
For the cleaned-data experiments, model checkpoints and inference configurations were selected using validation data only.
These configurations were fixed before final evaluation, and the test sets were used only for that evaluation, with validation coordinate-perturbation diagnostics and retrospective trajectory filtering documented in \Cref{app:forensics,app:clean1000}.

\subsection{Stage I: Quantum Chemistry Property Prediction}
\label{subsec:stage1_dft}

We first examine how accurately a pretrained Transformer generating discrete text tokens via 3D rotary positions can fit B3LYP/6-31G* quantum properties on large-scale molecular data, a regime traditionally modeled with $\mathrm{SO}(3)$ equivariant tensor products, explicit bond angles and torsions, and continuous scalar regression heads.

\paragraph{Data and evaluation protocol.}
We train from base \texttt{Qwen3.8-27B} on $10{,}279{,}428$ PubChemQC~\citep{nakata2017pubchemqc,nakata2023pubchemqcpm6} structures with B3LYP/6-31G* labels across ten elements---$\text{H, B, C, N, O, F, Si, P, S, Cl}$---omitting SMILES from model inputs and retaining native SDF atom order within right-handed principal inertia frames, as described in \Cref{subsec:symmetry_analysis}.
For held-out evaluation, we construct a stratified $1{,}000$-molecule test benchmark denoted \texttt{Clean-1000} from held-out PubChemQC test shards across $20$ atom-count and element-composition strata, enforcing zero overlap in RDKit canonical non-isomeric connectivity keys and PubChem compound identifiers against all $10{,}279{,}428$ training molecules.
\Cref{app:clean1000} details the panel's construction history, graph-normalization scope, and tautomer and scaffold boundaries.

The five targets are HOMO energy, LUMO energy, HOMO--LUMO gap, residual energy $E_{\mathrm{res}}=E_{\mathrm{total}}-\sum_i E_{\mathrm{ref}}(Z_i)$, and electric dipole norm.
ATOM serializes residual energy per atom $E_{\mathrm{res}}/N$ in the JSON target and reconstructs total energy as $\widehat{E}_{\mathrm{total}} = N\cdot \widehat{(E_{\mathrm{res}}/N)} + \sum_i E_{\mathrm{ref}}(Z_i)$, while per-atom MAE is computed directly on $E_{\mathrm{res}}/N$.
Elemental reference energies are fitted by ridge least squares on training data only rather than obtained from independent isolated-atom calculations, and symbolic LLM prompts include the same reference table.
Total-energy errors reconstruct the shared reference and therefore equal residual-energy errors.
Both domain-specific geometric baselines---energy-only AllScAIP~\citep{qu2026allscaip} and five-property multitask GemNet-OC~\citep{gasteiger2022gemnetoc}---are trained from scratch for $30$ epochs on the same $10{,}279{,}428$ PubChemQC training split and evaluated with their validation-selected EMA weights, using no external pretrained weights.
To probe higher-epoch behavior of the same 3D-RoPE interface under a smaller compute budget, we also include \texttt{ATOM-85M}, a compact pure full-attention Transformer trained from scratch for $235$ epochs, alongside the standalone five-epoch validation-selected EMA \texttt{ATOM-27B} checkpoint evaluated under its original single-pass greedy protocol prior to canonicalized multi-domain unification in \Cref{subsec:stage4_unify}.
Every method has $1{,}000$ collected prediction attempts; all four local scientific models and GPT-6 Astra are valid on all $1{,}000/1{,}000$ molecules, versus $927/1{,}000$ for Qwen3.8-27B.
\Cref{tab:quantum} reports each method's valid support, and \Cref{fig:perf_overview}a and \Cref{tab:quantum_common} compare the identical $927$-case common-valid intersection.

\paragraph{Results.}
Five-epoch ATOM-27B reaches $0.6896$~kcal/mol total-energy MAE against the B3LYP/6-31G* reference, or $0.0165$~kcal/mol/atom, with $872/1{,}000$ predictions within $1.0$~kcal/mol.
On total-energy MAE, ATOM-27B is $15.0\%$ higher than energy-only AllScAIP at $0.5995$~kcal/mol and $5.72\times$ higher than multitask GemNet-OC at $0.1205$~kcal/mol, whereas on the separate within-$1.0$-kcal/mol threshold metric ATOM-27B reaches $87.2\%$ versus $85.4\%$ for AllScAIP and $99.2\%$ for GemNet-OC in \Cref{tab:quantum_full_energy}.
Across upper error quantiles on \texttt{Clean-1000}, ATOM-27B also achieves slightly lower $90$th, $95$th, and $99$th percentile absolute energy errors than AllScAIP---$1.16$, $1.65$, and $4.58$ versus $1.20$, $1.76$, and $5.09$~kcal/mol---while its higher mean error and common-panel RMSE reflect a narrow tail of valid numeric predictions on strained high-residual molecules up to $97.93$~kcal/mol on \texttt{CID~14338984} in \Cref{app:clean1000}.
ATOM-27B's HOMO, LUMO, gap, and dipole MAEs are $0.4477$, $0.5142$, $0.7310$~kcal/mol, and $0.0213$~a.u., respectively.
ATOM-85M reaches $0.2971$~kcal/mol energy MAE, $50.4\%$ below AllScAIP, while remaining $2.47\times$ above GemNet-OC's $0.1205$~kcal/mol.
Because parameter counts, architectures, and training durations of $5$, $30$, and $235$ epochs all differ, these comparisons reflect fixed checkpoints rather than a matched-compute or epoch-only isolation.

The zero-shot symbolic LLMs remain substantially less accurate: Qwen3.8-27B and GPT-6 Astra yield $25.3104$ and $21.1924$~kcal/mol on their respective valid supports.
On the same $927$ common-valid molecules, their energy MAEs are $25.3104$ and $20.2237$, compared with $0.7067$ for ATOM-27B, $0.3002$ for ATOM-85M, $0.5902$ for AllScAIP, and $0.1192$~kcal/mol for GemNet-OC.
On that matched support, GPT-6 Astra incurs $28.6\times$ higher energy MAE while consuming $24.2\times$ more total tokens per query than ATOM-27B, at $8{,}169.2$ versus $337.9$ tokens in \Cref{tab:quantum_common_tokens}.

\begin{table}[htbp]
    \centering
    \caption{Stage~I results on the PubChemQC Clean-1000 panel against B3LYP/6-31G* DFT labels.
    Every method has 1,000 collected attempts; MAEs use the valid answers shown, without clipping finite errors.
    Tokens are mean input/output counts over the same valid support, including API reasoning tokens and the native end token; ATOM-85M token counts were not recorded in the cached predictions.
    A matched 927-case comparison is provided in \Cref{tab:quantum_common}.}
    \label{tab:quantum}
    \resizebox{\textwidth}{!}{%
    \begin{tabular}{lccccccc}
        \toprule
        \textbf{Model} & \textbf{Epochs} & \textbf{Valid / 1,000} & \textbf{Tokens / Query} & \textbf{$E$ MAE} & \textbf{HOMO / LUMO} & \textbf{Gap} & \textbf{Dipole} \\
         & & & (In / Out) & (kcal/mol) & (kcal/mol) & (kcal/mol) & (a.u.) \\
        \midrule
        \multicolumn{8}{l}{\textit{Domain-Specific Geometric Models}} \\
        AllScAIP~\citep{qu2026allscaip} & 30 & 1,000/1,000 & --- & 0.5995 & --- & --- & --- \\
        GemNet-OC~\citep{gasteiger2022gemnetoc} & 30 & 1,000/1,000 & --- & 0.1205 & 0.1568 / 0.1472 & 0.2198 & 0.0069 \\
        \midrule
        \multicolumn{8}{l}{\textit{Language Models (Autoregressive Token Generation)}} \\
        Qwen3.8-27B & 0 & 927/1,000 & 1,676.9 / 49,817.1 & 25.3104 & 53.9011 / 22.6705 & 44.6887 & 0.5301 \\
        GPT-6 Astra & 0 & 1,000/1,000 & 1,306.3 / 6,930.2 & 21.1924 & 4.3771 / 4.8040 & 6.1156 & 0.3439 \\
        ATOM-27B & 5 & 1,000/1,000 & 265.2 / 73.5 & 0.6896 & 0.4477 / 0.5142 & 0.7310 & 0.0213 \\
        ATOM-85M & 235 & 1,000/1,000 & --- & 0.2971 & 0.2558 / 0.2682 & 0.3898 & 0.0119 \\
        \bottomrule
    \end{tabular}%
    }
\end{table}

\FloatBarrier
\subsection{Stage II: Experimental Protein Folding Stability}
\label{subsec:verify_protein}

Stage~II evaluates generalization to wet-lab biomolecular thermodynamics by predicting scalar experimental folding free energies $\Delta G_{\text{fold}}$ and mutation stability shifts $\Delta\Delta G$ on held-out protein families without test-time conformational sampling.

\textbf{Datasets, Split Hygiene, and Experimental Setup.}
We evaluate on the official $364$-protein benchmark and archived ensemble release from BioEmu~\citep{lewis2025bioemu,lewis2025bioemuzenodo}, denoted \texttt{BioEmu-Test-364}, which comprises $95$ wild-type domains and $269$ single and double mutants across $97$ wild-type families.
Under BioEmu's \texttt{analyze\_ddg} protocol in \texttt{bioemu\_benchmarks} version \texttt{0.0.2.post1}, which evaluates ensembles at $295$~K whereas symbolic-LLM prompts specify $298$~K and native ATOM prompts omit explicit temperature, $267$ mutants have an in-panel wild-type entry for $\Delta\Delta G$ evaluation, while two orphan mutants, \texttt{EEHEE\_rd3\_1587\_\_Q41W} and \texttt{EHEE\_rd3\_0053\_\_A16E}, lack an in-panel wild-type measurement.
Each language model---\texttt{ATOM-27B}, \texttt{Qwen3.8-27B}, and \mbox{\texttt{GPT-6 Astra}}---receives co-framed wild-type reference coordinates $F$, $6.0~\text{\AA}$ heavy-atom pocket coordinates extracted around the mutation site on the reference backbone rather than from independently folded mutant structures, and explicit residue substitution labels, as shown in \Cref{app:prompt_examples}.
For the $15$ destabilized background wild-type constructs spanning $44$ mutant pairs, \texttt{ATOM-27B} specifies both the target and experimental wild-type variants as edits to $F$ and predicts $\widehat{\Delta\Delta G}(\text{mut}\leftarrow\text{WT})$ in a single 3D pass across all $267$ pairs, whereas \mbox{\texttt{GPT-6 Astra}} and \texttt{Qwen3.8-27B} predict shifts relative to $F$ and subtract $15$ reused background predictions via $\widehat{\Delta\Delta G}(\text{mut}\leftarrow\text{WT}) = \widehat{\Delta\Delta G}(\text{mut}\leftarrow F) - \widehat{\Delta\Delta G}(\text{WT}\leftarrow F)$ without paired-$\Delta G$ fallback.
BioEmu is evaluated from its archived generative diffusion ensembles of $511{,}478$ sampled conformations, or roughly $1{,}405$ conformations per protein, rather than from language prompts; our comparison therefore evaluates scalar free-energy prediction accuracy against this ensemble benchmark and symbolic LLMs rather than conformational ensemble quality or specialized supervised mutation predictors such as ThermoMPNN~\citep{dieckhaus2024thermompnn} and Stability Oracle~\citep{diaz2024stabilityoracle}.
Warm-starting from the five-epoch Stage~I molecular checkpoint, the Stage~II \texttt{ATOM-27B} specialist trains for $768$ steps, totaling $679{,}808$ exposures across $605{,}569$ distinct pool members under globally normalized token-weighted cross-entropy, on $394{,}661$ admitted MegaScale~\citep{tsuboyama2023megascale} experimental observations---compiled into $362{,}841$ pure-3D $\Delta G$ and $329{,}311$ relative-only $\Delta\Delta G$ core task views---and $3{,}645$ curated literature stability records following \citet{stourac2021fireprotdb} and \citet{musil2026fireprotdb2}, paired with auxiliary conformation, sequence-bridge, and same-backbone $8$-pack tasks in \Cref{app:protein_laws}.
Across labeled and auxiliary pools, we exclude MMseqs2-detected hits to validation and test sequences with identity $\ge 40\%$, alignment and target lengths each $\ge 20$ residues, and $E \le 10^{-3}$ under search sensitivity $8.0$.
For the reported specialist, model selection, the decoupled relative-$\Delta\Delta G$ task formulation, and the fixed three-view $\Delta G$ combination weights $0.5\,\text{3D} + 0.3\,\text{Seq} + 0.2\,\text{Pack}$ with zero affine rescaling are determined on an isolated $322$-protein validation split, where the selected model reaches $0.8887$~kcal/mol out-of-fold $\Delta G$ MAE and $0.6104$~kcal/mol $\Delta\Delta G$ MAE in \Cref{app:protein_laws}, before evaluating on \texttt{BioEmu-Test-364}.
We compare single-pass pure-3D inference, denoted \texttt{ATOM-27B 1-Pass}, and the validation-locked three-view convex combination, denoted \texttt{ATOM-27B 3-Pass} and applied to $\Delta G$ only while $\Delta\Delta G$ always uses single-pass pure-3D inference, against BioEmu's released ensembles and aligned \texttt{Text3D} \texttt{Qwen3.8-27B} and \mbox{\texttt{GPT-6 Astra}}.
To account for correlated variants sharing a wild-type scaffold, paired MAE differences between \texttt{ATOM-27B} and BioEmu use a non-parametric wild-type family cluster bootstrap with $B = 10{,}000$ multinomial cluster resamples under fixed seed \texttt{20261211} across all $97$ wild-type families, $95$ of which contain in-panel $\Delta\Delta G$ pairs, micro-averaging per-item absolute errors by total resampled cluster size and reporting $2.5\%$ and $97.5\%$ empirical quantiles.

\textbf{Results.}
\Cref{fig:perf_overview}b and \Cref{tab:protein} summarize three findings, with $100\%$ valid coverage across all $364$ $\Delta G$ and $267$ $\Delta\Delta G$ cases on ATOM, BioEmu, and GPT-6 Astra.
First, on the $267$-pair mutation stability benchmark, single-pass pure-3D \texttt{ATOM-27B} at $875$ tokens per scored pair---$15.2\times$ fewer total tokens than \mbox{\texttt{GPT-6 Astra}} across its $282$ mutation requests in \Cref{app:prompt_examples}---achieves the clearest gain at $0.5627$~kcal/mol direct $\Delta\Delta G$ MAE, with $\text{RMSE} = 0.7822$~kcal/mol, $r = 0.662$, and $\rho = 0.644$.
Splitting the $267$ pairs into $241$ single-amino-acid and $26$ double-amino-acid substitutions, \texttt{ATOM-27B} reaches $0.5514$ and $0.6669$~kcal/mol, compared with $0.6826$ and $1.2323$~kcal/mol for BioEmu and $0.6996$ and $0.9659$~kcal/mol for \mbox{\texttt{GPT-6 Astra}}.
By contrast, 1-pass and 3-pass $\Delta G$ subtraction yield $0.9141$ and $0.8348$~kcal/mol because directly predicting a local relative free-energy shift avoids compounding two absolute folding-energy errors across wild-type zero points.
Relative to BioEmu's $511\text{k}$-conformation ensemble at $0.7361$~kcal/mol with $r = 0.612$ and $\rho = 0.609$, \texttt{ATOM-27B} lowers $\Delta\Delta G$ MAE by $23.6\%$, giving $\Delta\text{MAE} = -0.1734$~kcal/mol with a $95\%$ family-bootstrap CI of $[-0.2564, -0.0942]$, and lowers $\Delta\Delta G$ MAE by $22.4\%$ relative to full-coverage \mbox{\texttt{GPT-6 Astra}} at $0.7255$~kcal/mol.
Second, on absolute folding free energies, single-pass pure-3D \texttt{ATOM-27B} at $791$ tokens per query reaches $0.8815$~kcal/mol All-$364$ $\Delta G$ MAE with $r = 0.488$, giving $\Delta\text{MAE} = +0.0256$~kcal/mol versus BioEmu with a $95\%$ CI of $[-0.1235, +0.1669]$.
The validation-locked three-view combination \texttt{ATOM-27B 3-Pass}, using $2{,}611$ total tokens per query or $4.7\times$ fewer than \mbox{\texttt{GPT-6 Astra}}, reaches $0.8491$~kcal/mol with $\text{RMSE} = 1.0527$~kcal/mol, $r = 0.523$, $\rho = 0.515$, WT-$95$ MAE $0.9172$, and Mut-$269$ MAE $0.8251$, matching BioEmu closely at $\Delta\text{MAE} = -0.0068$~kcal/mol with a $95\%$ CI of $[-0.1441, +0.1195]$ without test-time conformational sampling.
Third, under identical cycle-aligned direct $\Delta\Delta G$ scoring on primary \texttt{BioEmu-Test-364} prompts, zero-shot \texttt{Qwen3.8-27B} at $67{,}173$ tokens per query yields $2.8603$~kcal/mol $\Delta G$ MAE on $303/364$ valid cases and $0.9544$~kcal/mol $\Delta\Delta G$ MAE on $214/267$ valid cases, or $2.2606$~kcal/mol on $188/267$ under paired $\Delta G$ subtraction.
Zero-shot \mbox{\texttt{GPT-6 Astra}} at $12{,}251$ tokens per query covers all $364/364$ $\Delta G$ and $267/267$ $\Delta\Delta G$ cases, reaching $1.0940$~kcal/mol $\Delta G$ MAE---$27.8\%$ above BioEmu's $0.8559$---and $0.7255$~kcal/mol direct $\Delta\Delta G$ MAE with $r = 0.659$ and $\rho = 0.657$, or $0.7826$~kcal/mol under paired $\Delta G$ subtraction.

\begin{table}[htbp]
    \centering
    \caption{Stage~II comparison on BioEmu-Test-364 experimental protein stability under pure primary requests and cycle-aligned direct $\Delta\Delta G$ evaluation.
    ATOM-27B, BioEmu, and GPT-6 Astra cover all $364/364$ $\Delta G$ and $267/267$ $\Delta\Delta G$ cases; Qwen3.8-27B covers $303/364$ $\Delta G$ ($81/95$ WT, $222/269$ Mut) and $214/267$ $\Delta\Delta G$.
    The 3-Pass blend applies strictly to absolute $\Delta G$; direct $\Delta\Delta G$ is always single-pass pure 3D ($875$ tokens/query across $267$ relative-task requests on ATOM, while GPT-6 Astra reuses $15$ background predictions across $282$ requests; \Cref{app:prompt_examples}; best full-coverage results in bold).}
    \label{tab:protein}
    \resizebox{\textwidth}{!}{%
    \begin{tabular}{llcccccc}
        \toprule
        \textbf{Model} & \textbf{Inference Paradigm} & \textbf{Tokens / Query} & \textbf{All-364 $\Delta G$} & \textbf{WT-95 $\Delta G$} & \textbf{Mut-269 $\Delta G$} & \textbf{267-Pair $\Delta\Delta G$} & \textbf{$\Delta\Delta G$ $r$} \\
         &  & ($\Delta G$ In / Out $\downarrow$) & (kcal/mol $\downarrow$) & (kcal/mol $\downarrow$) & (kcal/mol $\downarrow$) & (kcal/mol $\downarrow$) & ($\uparrow$) \\
        \midrule
        Qwen3.8-27B & Zero-Shot Text3D (\texttt{xhigh}, $128\text{k}$) & 67,173 (11.3k / 55.9k) & 2.8603$^{\text{a}}$ & 1.9621$^{\text{a}}$ & 3.1880$^{\text{a}}$ & 0.9544$^{\text{a}}$ & 0.314$^{\text{a}}$ \\
        GPT-6 Astra & Zero-Shot Text3D (\texttt{high}, $128\text{k}$) & 12,251 (8.3k / 3.9k) & 1.0940 & 1.0659 & 1.1039 & 0.7255 & 0.659 \\
        BioEmu Official~\citep{lewis2025bioemu} & Generative Ensemble ($1{,}405$/prot) & --- & 0.8559 & 0.9216 & 0.8327 & 0.7361 & 0.612 \\
        \midrule
        ATOM-27B (1-Pass) & Single-Pass Pure 3D & \textbf{791 (772 / 19)} & 0.8815 & 0.9483 & 0.8579 & \textbf{0.5627} & \textbf{0.662} \\
        ATOM-27B (3-Pass) & Val-Locked 3D+Seq+Pack ($\Delta G$) & 2,611 (2,346 / 265) & \textbf{0.8491} & \textbf{0.9172} & \textbf{0.8251} & --- & --- \\
        \bottomrule
    \end{tabular}%
    }
    \par\vspace{2pt}
    \begin{minipage}{0.98\textwidth}\footnotesize
    $^{\text{a}}$Valid support: $303/364$ All $\Delta G$, $81/95$ WT, $222/269$ Mut, $214/267$ direct $\Delta\Delta G$ ($2.2606$~kcal/mol on $188/267$ under paired subtraction; retaining these $214$ predictions and imputing $\widehat{\Delta\Delta G}=0$ only for the $53$ missing pairs yields $0.9701$~kcal/mol and $r = 0.262$ across all $267$ pairs).
    \end{minipage}
\end{table}

\FloatBarrier
\subsection{Stage III: Condensed-Matter Phase Equilibria}
\label{subsec:verify_phase}

Stage~III evaluates condensed-matter and petrological phase equilibria across $300$\textendash$2{,}500$~K and $0$\textendash$25$~GPa, comparing direct 3D rotary perception trained on crystal geometries and experimental/assessed compilations against zero-shot symbolic language modeling and multi-stage first-principles phonon and MD pipelines~\citep{tip2026phase}.

\textbf{Benchmark Protocol, Physics-Stack Comparison, and Experimental Setup.}
We evaluate on the $527$-query \texttt{Phase-TIP} suite aligned to TIP~\citep{tip2026phase}, separating unseen target phases and melt lineages from unseen $(T,P)$ state points on known polymorphs as detailed in \Cref{app:phase_protocol}.
The primary evaluation spans three task families: six held-out quaternary silicate and oxide end-members from TIP denoted \texttt{HP-6}---monticellite, merwinite, akermanite, diopside, pyrope, and grossular---tested on single-crystal $S_{298}$, $B_0$, high-$P,T$ volume $V$, and $144$ formation-reaction state points $\Delta G_{\text{rxn}}$ across six correlated reaction chemistries; $84$ zero-exposure calorimetry solids from publicly available thermochemical compilations alongside $32$ unseen $(T,P)$ state points and $8$ boundary pressures $P_{\text{tr}}(T)$ across five $\text{SiO}_2$ polymorphs; and $50$ lineage-isolated coexisting silicate melt and mineral compositions denoted \texttt{T4} following the experimental petrology benchmarks of \citet{hirschmann2008lepr}, \citet{ghiorso2002pmelts}, \citet{ghiorso2015rhyolitemelts}, and \citet{nielsen2015traceds}.
The comparison between \texttt{ATOM-27B} and TIP spans distinct training inputs: \texttt{TIP pre} trains on $>10^8$ DFT frames plus $111{,}402$ quasi-harmonic phonon surfaces, \texttt{TIP mid} adds $85{,}774$ anharmonic molecular-dynamics state points without experimental calibration, and \texttt{TIP post} adds experimental calibration on $27$ Ca--Mg--Al--Si--O anchors while holding out \texttt{HP-6}.
By contrast, the Stage~III \texttt{ATOM-27B} specialist starts from base \texttt{Qwen3.8-27B} and trains for $983$ steps, or $6.2$ epochs, using zero phonon or MD trajectories.
Its $40{,}607$ training views pair standardized \texttt{MC3D}~\citep{huber2026mc3d} and \texttt{COD}~\citep{grazulis2012cod} crystal cells with assessed and publicly available thermodynamic compilations~\citep{holland2011ds62,hp2012ds62,stixrude2024slb} and published experimental diffraction and petrology measurements~\citep{grazulis2012cod,hirschmann2008lepr,nielsen2015traceds,ghiorso2015rhyolitemelts}, holding out target test phases and selecting the direction-first reaction schema on a $430$-query validation split in \Cref{app:phase_ablation}.

\textbf{Results.}
\Cref{fig:perf_overview}c and \Cref{tab:phase_main} summarize results across the three generalization regimes, with \texttt{ATOM-27B} producing $526/527$ valid JSON responses at $840$ single-pass tokens per query.
On unseen single-crystal thermodynamics, \texttt{ATOM-27B} reaches $1.17$~$\text{J}/(\text{K}\cdot\text{mol}\cdot\text{atom})$ MAE on held-out \texttt{HP-6} $S_{298}$ with $r = 0.713$ and $\rho = 0.886$, close to uncalibrated \texttt{TIP pre} at $1.13$ and \texttt{TIP mid} at $1.14$ while trailing calibrated \texttt{TIP post} at $0.63$.
It also attains $0.54~\text{\AA}^3$/atom MAE on \texttt{HP-6} high-$P,T$ cell volume and $2.57$~$\text{J}/(\text{K}\cdot\text{mol}\cdot\text{atom})$ heat-capacity MAE across the $84$ zero-exposure calorimetry solids, whereas held-out bulk modulus $B_0$ remains substantially weaker at $29.9\%$ mean relative error, or $39.96$~GPa MAE, versus $15.2\%$, $13.4\%$, and $6.8\%$ for TIP, reflecting sparse $B_0$ supervision across only $417$ training views in \Cref{app:phase_ablation}.
On polymorph competition and multi-phase reactions, \texttt{ATOM-27B} reaches $90.6\%$ exact accuracy on the $32$ unseen $\text{SiO}_2$ $(T,P)$ state points, $87.5\%$ across all $64$ points, and $0.60$~GPa MAE on $\text{SiO}_2$ boundary pressures $P_{\text{tr}}(T)$, while trailing TIP on held-out \texttt{HP-6} formation reactions at $37.53$~meV/atom MAE and $83.3\%$ stable-side accuracy versus $19.30$, $14.30$, and $9.60$~meV/atom.
Finally, on coexisting silicate melts and minerals (\texttt{T4}) outside TIP's crystalline scope, \texttt{ATOM-27B} reaches $2.72$~wt\% MAE on $49/50$ valid cases versus $10.56$~wt\% on $40/50$ for \texttt{Qwen3.8-27B}, or $3.10$ versus $10.47$~wt\% on their $39$ shared valid cases, while \texttt{Qwen3.8-27B} at $54{,}850$ tokens per query incurs $6.85$ on $S_{298}$ and $120.34$~meV/atom across all $144/144$ reaction states, roughly $3.2\times$ the error of \texttt{ATOM-27B}.
We exclude \mbox{\texttt{GPT-6 Astra}} from Phase-TIP rankings because explicit chemical formulas identify published \texttt{HP11} table entries that it reproduces verbatim while abstaining on all $144/144$ multi-phase reaction points and all $8/8$ $\text{SiO}_2$ boundary pressures, with full recorded outputs documented in \Cref{app:phase_protocol}.

\begin{table}[htbp]
    \centering
    \caption{Stage~III comparison across the 527-query Phase-TIP suite spanning different training/physics stacks: zero-shot Text3D Qwen3.8-27B, published results from simulation-trained TIP models~\citep{tip2026phase} (only TIP post includes experimental calibration), and single-pass experiment-trained ATOM-27B.
    TIP entries are literature references; identical state-point support and $B_0$ percentage aggregation are unverified.
    HP-6 ($6$ reactions $\times 24$ state points $= 144$) and T4 Melt/Mineral evaluate unseen target phases/lineages, whereas $\text{SiO}_2$ Unseen-32 evaluates unseen $(T,P)$ state points on known silica polymorphs.
    GPT-6 Astra is excluded due to published-table reproduction on identifiable formulas paired with $0/144$ reaction and $0/8$ $P_{\text{tr}}$ predictions; best included results per column in bold.}
    \label{tab:phase_main}
    \resizebox{\textwidth}{!}{%
    \begin{tabular}{llccccccc}
        \toprule
        \textbf{Model} & \textbf{Training / Physics Stack} & \textbf{Tokens / Query} & \textbf{Held-Out $S_{298}$} & \textbf{Held-Out $B_0$} & \textbf{Rxn $\Delta G_{\text{rxn}}$} & \textbf{$\text{SiO}_2$ Unseen-32} & \textbf{$\text{SiO}_2$ $P_{\text{tr}}$} & \textbf{T4 Melt/Mineral} \\
         &  & (527-Avg In / Out $\downarrow$) & ($\text{J}/(\text{K}\cdot\text{mol}\cdot\text{at})$ $\downarrow$) & (Rel. Err. \% $\downarrow$) & (meV/at $\downarrow$) & (State Acc. $\uparrow$) & (GPa $\downarrow$) & (wt\% MAE $\downarrow$) \\
        \midrule
        Qwen3.8-27B & Zero-Shot Text3D (\texttt{xhigh}, $128\text{k}$) & 54,850 (2.0k / 52.9k) & 6.85 & 21.8\% & 120.34 (144/144) & 62.5\% & 1.23 (8/8) & 10.56 (40/50)$^{\text{a}}$ \\
        TIP pre~\citep{tip2026phase} & $>10^8$ DFT $+$ $111\text{k}$ QHA & --- & 1.13 & 15.2\% & 19.30 & Unreleased & Unreleased & Inapplicable \\
        TIP mid~\citep{tip2026phase} & $+85.8\text{k}$ Anharmonic MD & --- & 1.14 & 13.4\% & 14.30 & Unreleased & Unreleased & Inapplicable \\
        TIP post~\citep{tip2026phase} & $+$ Exp.\ HP27 Calibration & --- & \textbf{0.63} & \textbf{6.8\%} & \textbf{9.60} & Unreleased & Unreleased & Inapplicable \\
        \midrule
        ATOM-27B & Crystal Structures + Exp.\ (0 QHA/MD) & \textbf{840 (685 / 155)} & 1.17 & 29.9\% & 37.53 (144/144) & \textbf{90.6\% (29/32)} & \textbf{0.60 (8/8)} & \textbf{2.72 (49/50)}$^{\text{a}}$ \\
        \bottomrule
    \end{tabular}%
    }
    \par\vspace{2pt}
    \begin{minipage}{0.98\textwidth}\footnotesize
    $^{\text{a}}$T4 entries use each model's valid outputs without imputation, key repair, renormalization, or clipping: Qwen3.8-27B had nine key-suffix mismatches and one empty stop response, and one ATOM-27B prediction exceeded the absolute $200$ bound; on their $39/50$ shared valid cases, MAEs are $10.4728$ for Qwen3.8-27B and \textbf{3.0953}~wt\% for ATOM-27B.
    \end{minipage}
\end{table}

\FloatBarrier
\subsection{Representation Efficiency Versus Coordinate Text}
\label{subsec:repr_efficiency}

\begin{figure}[htbp]
    \centering
    \includegraphics[width=0.96\textwidth]{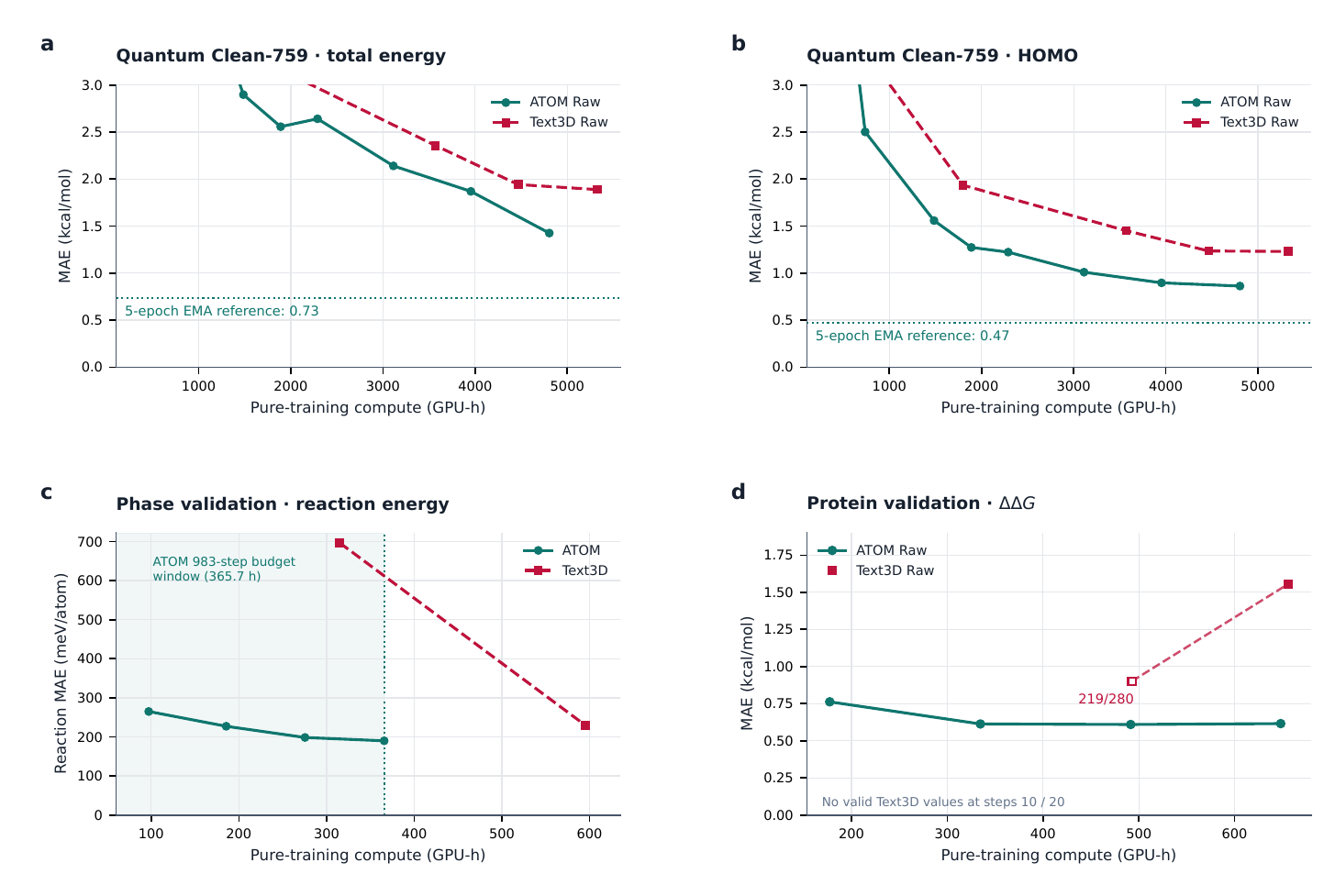}
    \caption{Controlled accuracy trajectories versus pure-training compute cost in GPU-hours under matched initializations, batch orders, globally normalized objectives, and learning-rate schedules.
    (a,b) Quantum \texttt{Clean-759} total energy and HOMO orbital MAE ($0$\textendash$3$~kcal/mol range; $n = 759$ strictly non-overlapping \texttt{Clean-1000} molecules), with the five-epoch EMA reference on the same $759$ molecules marked by dotted lines ($0.73$ and $0.47$~kcal/mol).
    (c) Phase validation reaction $\Delta G_{\text{rxn}}$ MAE across 603 common state points, showing ATOM's complete 365.7 GPU-hour (983-step) budget window alongside Text3D through Step 492 (595.1 GPU-hours).
    (d) Protein validation direct mutation $\Delta\Delta G$ MAE across 280 pairs within the $\sim\!650$ GPU-hour cap (hollow square denotes partial 219/280 coverage at Step 30; Steps 10 and 20 yield zero valid Text3D outputs).}
    \label{fig:compute_scaling}
\end{figure}

Having evaluated domain-specific checkpoints across molecules, proteins, and condensed-matter phases, we next measure the computational and accuracy trade-offs of the ATOM interface relative to fine-tuning the same backbone on Cartesian coordinate text, denoted \texttt{Text3D}.
To ensure an optimization-matched comparison, each \texttt{Text3D} control starts from the same checkpoint initialization, batch order, globally normalized token-weighted cross-entropy, and per-step learning-rate schedule as its native counterpart, as summarized in \Cref{fig:perf_overview}d, \Cref{fig:compute_scaling}, and \Cref{tab:duel_text3d}, with step-wise curves and equal-step breakdowns in \Cref{app:step_scaling}.
Each \texttt{Text3D} run replaces periodic element tokens, 3D rotary positions, and bidirectional structure masks with canonical Cartesian coordinate strings---formatted to \texttt{.4f} on molecules and full nine-digit FP32 round-trip strings without truncation on proteins and crystals---under standard 1D causal attention.
Observed differences therefore reflect the full geometric interface rather than rotary position encoding in isolation.
For the all-atom protein budget control, the single-pass native arm at $0.9128$~kcal/mol $\Delta G$ and $0.5946$~kcal/mol $\Delta\Delta G$ over $648.1$~GPU-hours is the semantic-weighted single-pass run matched to the $41$-step, $655.8$-GPU-hour \texttt{Text3D} cap, distinct from the Stage~II relative-only specialist at $0.8815$ single-pass or $0.8491$ three-pass $\Delta G$ and $0.5627$~kcal/mol $\Delta\Delta G$.

During distributed BF16 training in \Cref{fig:perf_overview}d and \Cref{tab:duel_text3d}, assigning one periodic token per atom compresses all-atom protein prompts by $21.7\times$, from $16{,}777$ to $772$ input tokens per query, and lowers peak crystal activation memory by $24.5\%$, from $30.33$ to $22.89$~GiB.
Coordinate serialization correspondingly increases pure-training GPU-hours per $1{,}000$ identical steps by $2.33\times$ over the first $3{,}000$ molecular steps at $1{,}775.5$ versus $763.2$~GPU-hours, by $3.13\times$ on condensed-matter phases at $1{,}163.0$ versus $372.0$~GPU-hours, and by $19.0\times$ on untrimmed nine-digit all-atom proteins at $15{,}994.3$ versus $843.9$~GPU-hours normalized over $41$ \texttt{Text3D} steps with bounded CPU activation offload and $768$ native steps in \Cref{app:training_protocol}.

We separate accuracy under a common pure-training compute cap in \Cref{fig:compute_scaling} and \Cref{tab:duel_text3d} from equal-step accuracy in \Cref{app:step_scaling} and \Cref{tab:text3d_phase_samestep}.
On the $759$-molecule subset of \texttt{Clean-1000} logged across intermediate checkpoints, denoted \texttt{Clean-759}, we evaluate across all five observed \texttt{Text3D} compute caps of $906.6$, $1{,}798.8$, $3{,}570.4$, $4{,}467.0$, and $5{,}326.5$~GPU-hours, pairing each cap with the latest ATOM checkpoint at or below that budget at Steps~$1{,}000$, $2{,}000$, $4{,}000$, $5{,}000$, and $6{,}000$.
ATOM achieves lower MAE on all four energetic targets---total energy, HOMO, LUMO, and gap---at all five caps, reaching $1.4261$ versus $1.8889$~kcal/mol total energy MAE, a $24.5\%$ reduction, and $0.8629$ versus $1.2310$~kcal/mol HOMO MAE, a $29.9\%$ reduction, at $4{,}804.8$ versus $5{,}326.5$~GPU-hours.
At that cap, \texttt{Text3D} stops at Step~$3{,}000$, or roughly $0.60$~epoch, while showing lower energy RMSE and dipole MAE at four pre-convergence caps; the five-epoch ATOM specialist subsequently reaches $0.7318$ and $0.4677$~kcal/mol on the same $759$ molecules, and $0.6896$ and $0.4477$~kcal/mol across all $1{,}000$ \texttt{Clean-1000} cases.
On \texttt{BioEmu-Test-364} protein stability under the roughly $650$-GPU-hour cap---comparing $768$ native steps over $648.1$~GPU-hours against $41$ budget-capped \texttt{Text3D} steps over $655.8$~GPU-hours from the same quantum initialization---single-pass structure-only ATOM reduces folding $\Delta G$ MAE by $42.6\%$, from $1.5899$ to $0.9128$~kcal/mol with $r = 0.490$ versus $0.185$, and reduces direct mutation $\Delta\Delta G$ MAE by $56.6\%$, from $1.3686$ to $0.5946$~kcal/mol with $r = 0.613$ versus $0.170$.
On the $430$-query condensed-matter validation panel, within ATOM's $983$-step, $365.7$-GPU-hour cap, \texttt{Text3D} reaches Step~$246$ at $314.9$~GPU-hours with higher all-source validation reaction MAE at $696.82$ versus $189.92$~meV/atom across $603$ states---a $72.7\%$ reduction, while \texttt{Text3D} remains at $229.78$~meV/atom at $595.1$~GPU-hours---as well as higher \texttt{HP-32} validation reaction MAE at $124.45$ versus $34.07$~meV/atom and higher $S_{298}$ MAE at $8.62$ versus $3.83$~$\text{J}/(\text{K}\cdot\text{mol}\cdot\text{atom})$.
At equal step~$983$, where \texttt{Text3D} consumes $3.13\times$ compute at $1{,}143.2$ versus $365.7$~GPU-hours in \Cref{tab:text3d_phase_samestep}, sub-task performance divides along prompt structure: ATOM achieves lower error on held-out \texttt{HP-6} four-crystal silicate reactions at $37.53$ versus $51.32$~meV/atom and on anonymized solid--solid transitions at $558.1$ versus $726.1$~K with $75\%$ versus $50\%$ candidate-swap consistency, returns $3/3$ valid pyrope boundary pressures at $1.13$~GPa MAE versus $0/3$ valid outputs for \texttt{Text3D}, and reaches higher validation polymorph-grid accuracy at $40.9\%$ versus $15.3\%$.
Conversely, \texttt{Text3D} achieves lower equal-step error on formula-labeled validation all-source reactions at $156.34$ versus $189.92$~meV/atom, on \texttt{Calorimetry-90} $S_{298}$ at $5.12$ versus $6.45$, on named $\text{CaCO}_3$ $P_{\text{tr}}$ at $1.31$ versus $5.11$~GPa, and on \texttt{HP-6} single-crystal $B_0$ and $V$ at $36.48$ versus $39.96$~GPa and $0.479$ versus $0.535~\text{\AA}^3$/atom.

\begin{table}[htbp]
    \centering
    \caption{Controlled comparison between ATOM and coordinate-serialized Text3D across per-step pure-training efficiency and common-compute-cap accuracy across molecules, proteins, and condensed-matter phases.
    Molecular per-step rates use the first $3{,}000$ steps of both runs ($800.8$~GPU-h/$1{,}000$ across all $6{,}000$ ATOM steps).
    All rows report single-pass greedy decoding without multi-view blends, test-time augmentation, or checkpoint averaging, with lower-cost / lower-error entries in bold.}
    \label{tab:duel_text3d}
    \resizebox{\textwidth}{!}{%
    \begin{tabular}{llccc}
        \toprule
        \textbf{Regime / Budget Cap} & \textbf{Metric (Single Checkpoint, 1-Pass Greedy)} & \textbf{\texttt{Text3D} (Coord.\ Strings)} & \textbf{\texttt{ATOM} (\texttt{1 Atom = 1 Token})} & \textbf{Observed Diff.} \\
        \midrule
        \multicolumn{5}{l}{\textit{Cross-Scale Sequence Compression \& Per-Step Pure-Training Efficiency (Identical Batch Schedules)}} \\
        Quantum Molecules (first $3{,}000$ steps, $\text{GBS}=2{,}048$) & Pure-Train GPU-Hours / $1{,}000$ Steps ($\downarrow$) & 1,775.5 GPU-h & \textbf{763.2 GPU-h} & \textbf{2.33$\times$ faster} \\
        Condensed-Matter Phase ($983$-Step Control) & Pure-Train GPU-Hours / $1{,}000$ Steps ($\downarrow$) & 1,163.0 GPU-h & \textbf{372.0 GPU-h} & \textbf{3.13$\times$ faster} \\
        All-Atom Proteins ($768$- vs.\ $41$-Step Control)$^\ddagger$ & Pure-Train GPU-Hours / $1{,}000$ Steps ($\downarrow$) & 15,994.3 GPU-h & \textbf{843.9 GPU-h} & \textbf{19.0$\times$ faster} \\
        Protein Prompt \& Crystal Activation Footprint & Input Tokens / Query $\cdot$ Peak Crystal VRAM ($\downarrow$) & 16,777 tok $\cdot$ 30.33 GiB & \textbf{772 tok $\cdot$ 22.89 GiB} & \textbf{21.7$\times\downarrow$ $\cdot$ $-24.5\%$} \\
        \midrule
        \multicolumn{5}{l}{\textit{Stage~I Quantum Molecules (\texttt{Clean-759} non-overlapping subset, $4{,}804.8$ vs.\ $5{,}326.5$~GPU-h; Steps $6{,}000$ vs.\ $3{,}000$)}} \\
        Molecular Total Energy ($n=759/759$) & Total Energy MAE (kcal/mol $\downarrow$) & 1.8889 & \textbf{1.4261} (0.7318 @5 ep) & \textbf{$-24.5\%$ MAE} \\
        Frontier Orbital Eigenvalue ($n=759/759$) & HOMO Orbital MAE (kcal/mol $\downarrow$) & 1.2310 & \textbf{0.8629} (0.4677 @5 ep) & \textbf{$-29.9\%$ MAE} \\
        \midrule
        \multicolumn{5}{l}{\textit{Stage~II Experimental Protein Stability (\texttt{BioEmu-Test-364}, $648.1$ vs.\ $655.8$~GPU-h; Steps $768$ vs.\ $41$)}} \\
        Single-Pass Folding Stability ($364/364$) & $\Delta G$ MAE [kcal/mol $\downarrow$] ($r$ / $\rho$ $\uparrow$) & 1.5899 (0.185 / 0.235) & \textbf{0.9128 (0.490 / 0.482)} & \textbf{$-42.6\%$ MAE} \\
        Single-Pass Mutation Shift ($267/267$) & Direct $\Delta\Delta G$ MAE [kcal/mol $\downarrow$] ($r$ / $\rho$ $\uparrow$) & 1.3686 (0.170 / 0.193) & \textbf{0.5946 (0.613 / 0.627)} & \textbf{$-56.6\%$ MAE} \\
        \midrule
        \multicolumn{5}{l}{\textit{Stage~III Condensed-Matter Phase ($430$-Query Validation, Common Cap, $365.7$ vs.\ $314.9$~GPU-h; Steps $983$ vs.\ $246$)}} \\
        Solid-State Reaction $\Delta G_{\text{rxn}}$ ($603$ / \texttt{HP-32}) & All-Source / Silicate MAE (meV/atom $\downarrow$) & 696.82 / 124.45$^\S$ & \textbf{189.92 / 34.07} & \textbf{$-72.7\% / -72.6\%$} \\
        Crystal Entropy \& Heat Capacity ($92$ / $312$) & $S_{298}$ / $C_p$ MAE ($\text{J}/(\text{K}\cdot\text{mol}\cdot\text{at})$ $\downarrow$) & 8.62 / 2.55 & \textbf{3.83 / 2.36} & \textbf{$-55.6\% / -7.5\%$} \\
        Elasticity, Volume \& Compositions ($15$ / $129$ / $427$) & $B_0$ (GPa) / $V$ ($\text{\AA}^3$/at) / Comp.\ (wt\% $\downarrow$) & 35.45 / 2.20 / 2.53 & \textbf{30.62 / 1.91 / 2.32} & \textbf{$-13.6\%$ to $-8.3\%$} \\
        \bottomrule
    \end{tabular}%
    }
    \par\vspace{2pt}
    \begin{minipage}{0.98\textwidth}\footnotesize
    $^\ddagger$Normalized from $41$ untrimmed nine-digit \texttt{Text3D} steps ($655.8$~GPU-hours with bounded CPU activation offload) versus $768$ native \texttt{SemanticDG} steps ($648.1$~GPU-hours).
    $^\S$At $595.1$~GPU-hours (Step~$492$, $1.63\times$ native budget), \texttt{Text3D} validation reaction MAEs are $229.78 / 87.90$~meV/atom; equal-step ($983$-step, $3.13\times$ compute) test decompositions showing mixed wins are reported in \Cref{tab:text3d_phase_samestep}.
    \end{minipage}
\end{table}

\begin{figure}[htbp]
    \centering
    \includegraphics[width=\textwidth]{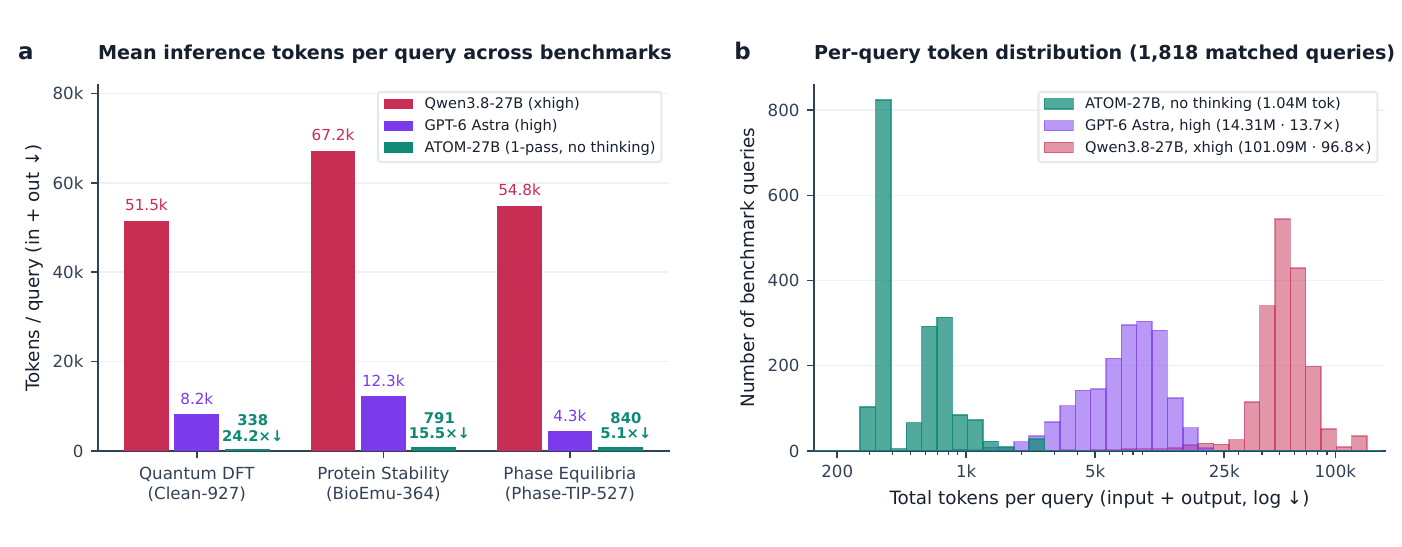}
    \caption{Measured inference token consumption across Qwen3.8-27B (\texttt{xhigh} thinking), GPT-6 Astra (\texttt{high} thinking), and single-pass Stage~I\textendash III ATOM-27B specialists (thinking disabled) over the 1,818 Stage~I\textendash III primary queries with recorded token counts across all three models: 927 common-valid Clean-1000 molecules, all 364 BioEmu-Test-364 primary folding queries, and all 527 Phase-TIP-527 queries.
    (a) Mean total tokens per query (input plus generated, linear scale; bar heights strictly proportional to measured means).
    (b) Empirical per-query token distribution (log scale).
    Ratios depend on each model's tokenizer and reasoning-trace mode rather than hardware FLOPs or wall-clock latency; the 527 phase queries include the 18 HP-6 reaction queries spanning 144 state points on which GPT-6 Astra returned no numerical predictions, and separate mutation-request totals are given in \Cref{app:prompt_examples}.}
    \label{fig:token_cost}
\end{figure}

As a supplementary inference-token accounting across the $1{,}818$ matched Stage~I\textendash III primary queries---$927$ common-valid \texttt{Clean-1000} molecules, all $364$ \texttt{BioEmu-Test-364} primary folding queries, and all $527$ \texttt{Phase-TIP} queries in \Cref{fig:token_cost,tab:unified}---single-pass Stage~I\textendash III ATOM-27B specialists with thinking disabled consume $1.04\text{M}$ total tokens, averaging $488$ prompt and $86$ generated tokens per query, compared with $14.31\text{M}$ for \mbox{\texttt{GPT-6 Astra}} under \texttt{high} thinking, or $13.7\times$ more, and $101.09\text{M}$ for \texttt{Qwen3.8-27B} under \texttt{xhigh} thinking, or $96.8\times$ more.
Because these zero-shot symbolic baselines generate extended reasoning traces, total API token ratios combine prompt serialization with reasoning-mode length under each model's tokenizer rather than measuring hardware latency or isolating geometry alone; on input prompts alone, single-token-per-atom encoding compresses query length by $4.9\times$, $10.8\times$, and $2.2\times$ against \mbox{\texttt{GPT-6 Astra}} and by $6.3\times$, $14.6\times$, and $2.9\times$ against \texttt{Qwen3.8-27B} across molecules, proteins, and phases.

\subsection{Single-Checkpoint Consolidation, Symmetry, and Capability Retention}
\label{subsec:stage4_unify}

\textbf{Single-Checkpoint Multi-Domain Consolidation.}
While \Cref{subsec:stage1_dft,subsec:verify_protein,subsec:verify_phase} establish interface-level generality across separate checkpoints, we next test weight-level consolidation in a single model, \texttt{Unified ATOM-27B}, without domain-specific heads, adapters, or routing.
Because single-stage joint mixing degraded condensed-matter reaction accuracy under larger molecular and protein pools while zero-replay scientific fine-tuning hijacked general prompts into JSON schemas, we adopt a four-stage consolidation recipe over canonically ordered \texttt{CC-DFS-3D} molecules, coupled \texttt{PC-Seq-3D} proteins, and non-idealized $6.0~\text{\AA}$ supercell \texttt{Mat2Seq} crystals, as documented in \Cref{app:training_protocol}.
For \texttt{Unified ATOM-27B} in \Cref{tab:unified}, protein and phase input token counts are reconstructed from compiled prompts and output counts from re-tokenized saved responses with end-token accounting.
We initialize the $1{,}216$-step multi-domain trunk from a $50{:}50$ Raw/EMA weight average at Step~$1{,}840$ of the canonicalized molecular foundation, itself initialized from the three-epoch Stage~I checkpoint.
Two domain-balanced branches of $640$ and $680$ steps are merged via validation-selected model-soup averaging~\citep{wortsman2022modelsoups}.
General-replay recovery then uses $320$ iterations with two optimizer updates each---$640$ main updates plus $40$ zero-learning-rate prewarm updates---and selects one final EMA checkpoint on four-panel composite validation performance.
Evaluated across the $1{,}818$ matched Stage~I\textendash III primary queries with thinking disabled in \Cref{tab:unified}, single-pass \texttt{Unified ATOM-27B} consumes $1.09\text{M}$ total tokens, averaging $511$ prompt and $86$ generated tokens per query---$13.2\times$ fewer than \mbox{\texttt{GPT-6 Astra}} and $93.1\times$ fewer than \texttt{Qwen3.8-27B}.
The prompt increase from $488$ to $511$ tokens reflects $6.0~\text{\AA}$ canonical supercell expansion on small unit cells.

Across held-out benchmarks in \Cref{tab:unified}, sharing weights produces clear gains on some observables and clear losses on others.
Relative to the standalone Stage~III phase specialist, \texttt{Unified ATOM-27B} lowers aggregate error across held-out \texttt{HP-6} silicate thermodynamics: $1.10$ versus $1.17$~$\text{J}/(\text{K}\cdot\text{mol}\cdot\text{atom})$ on $S_{298}$, $15.3\%$ versus $29.9\%$ relative error on $B_0$, and $30.49$ versus $37.53$~meV/atom on $144$-state $\Delta G_{\text{rxn}}$ while improving on three of the six individual reactions in \Cref{app:phase_protocol}, alongside $358.0$~K MAE across $8/8$ valid solid--solid $T_{\text{tr}}$ queries---or $395.2$ versus $558.1$~K across the $7/8$ queries shared with the specialist---and $0.26$ versus $0.60$~GPa $\text{SiO}_2$ $P_{\text{tr}}$ MAE across all $8/8$ queries.
On \texttt{BioEmu-Test-364} mutation stability, single-pass \texttt{Unified ATOM-27B} reaches $0.5921$~kcal/mol direct $\Delta\Delta G$ MAE across all $267$ pairs with $r = 0.626$, which is $19.6\%$ below BioEmu's $0.7361$ and $18.4\%$ below full-coverage \mbox{\texttt{GPT-6 Astra}} at $0.7255$~kcal/mol, though slightly above the Stage~II specialist at $0.5627$~kcal/mol.
Conversely, \texttt{Unified ATOM-27B} incurs higher errors than the dedicated specialists on molecular total energy, reaching $0.9218$ versus $0.6896$~kcal/mol across all $1{,}000$ \texttt{Clean-1000} molecules, $86.6\%$ versus $87.2\%$ within $1.0$~kcal/mol, and $0.9477$ versus $0.7067$~kcal/mol on the $927$-molecule common intersection.
A single high-residual outlier, \texttt{CID~101129755} with $E_{\text{res}} = +163.27$~kcal/mol and errors of $172.74$ versus $65.00$~kcal/mol, accounts for $46.4\%$ of the mean gap, leaving $0.7498$ versus $0.6252$~kcal/mol across the remaining $999$ molecules.
\texttt{Unified ATOM-27B} also incurs higher error on protein folding $\Delta G$---at $0.9555$ versus $0.8491$~kcal/mol under each model's validation-locked three-view blend of $[0.43, 0.35, 0.22]$ for unified versus $[0.50, 0.30, 0.20]$ for specialist, and $1.1762$ versus $0.8815$~kcal/mol in single-pass pure-3D mode---as well as on unseen $\text{SiO}_2$ state-point classification at $81.3\%$, or $26/32$, versus $90.6\%$, or $29/32$, and on coexisting melt and mineral compositions (\texttt{T4}) at $5.16$~wt\% on $50/50$ versus $2.72$~wt\% on $49/50$, or $5.18$ versus $2.72$~wt\% across their $49$ shared cases.
Because the unified pipeline simultaneously changes deterministic canonicalization, supercell expansion, replay interleaving, and checkpoint selection, these gains and losses represent observed system-level differences rather than isolated cross-domain transfer effects.

\textbf{Symmetry Verification and General-Benchmark Retention.}
\Cref{tab:invariance_duel} separates model-inference checks from canonicalizer preprocessing checks across the symmetry strategies of \Cref{subsec:symmetry_analysis} and \Cref{app:compiler}.
In a $64$-GPU model-inference comparison on $200$ validation molecules, the Stage~I specialist using a canonical principal-axis frame with non-canonicalized native SDF atom order suffers severe atom-order sensitivity: energy MAE jumps from $0.4879$~kcal/mol on native order to $301.16$, $127.24$, and $327.37$~kcal/mol under random $S_N$, reverse $S_N$, and $\mathrm{SO}(3) \times S_N$ transforms, with single-molecule drift up to $602.94$~kcal/mol.
By contrast, canonical \texttt{Unified ATOM-27B} produces $0.5440$~kcal/mol across all four group transforms with $0.0000$~kcal/mol observed GPU prediction drift on those $200$ molecules.
On the $500$-molecule validation panel, single-epoch stochastic permutation augmentation in \texttt{Unified-Perm}, trained for $983$ steps across $256$ GPUs, lowers random-order energy MAE from $305.99$~kcal/mol under non-canonical atom order to $1.65$\textendash$1.71$~kcal/mol, with $0.6177$~kcal/mol on native order and $10.96$~kcal/mol under full index reversal, reducing but not eliminating order sensitivity under a short post-training budget.
Separately, at the preprocessing frontend comparing input token sequences and float32 rotary positions rather than end-to-end model logits, deterministic canonicalization yields $0$ token-sequence mismatches across $500/500$ validation molecules with $0.0$ max float32 rotary difference, $32/32$ coupled wild-type and pocket protein trials with max float32 rotary difference $1.5\times 10^{-5}$, and $1{,}734/1{,}734$ periodic crystal trials under combined integer supercell tilings, $\mathrm{SO}(3)$ rotations, periodic shifts, and atom permutations, with max float32 rotary difference $6.5\times 10^{-4}$ on the $32$-crystal tensor check.
These frontend checks confirm input stability within stated tolerances and do not establish exact zero prediction drift on all arbitrary inputs.

Finally, interleaving prompt-disjoint general replay during multi-domain consolidation retains substantial general-language accuracy in \texttt{Unified ATOM-27B} while incurring pronounced drops in mathematics and coding relative to the pretrained \texttt{Qwen3.8-27B} reference in \Cref{tab:retention_think} and \Cref{app:grading}: \texttt{GSM8K-300} with \texttt{xhigh} thinking drops by $2.00$~percentage points from $96.67\%$ to $94.67\%$, with \texttt{direct} mode dropping from $58.33\%$ to $50.00\%$; \texttt{MMLU-1140} drops by $6.14$~pp from $89.21\%$ to $83.07\%$; \texttt{IFEval} drops by $10.28$~pp in prompt-level pass rate on supported constraints from $90.65\%$ to $80.37\%$ across the $321$ of $541$ prompts containing constraints in our $10$-rule built-in deterministic verifier, as detailed in the \Cref{tab:retention_think} footnote; \texttt{MATH-500} drops by $17.80$~pp from $91.00\%$ to $73.20\%$; and \texttt{HumanEval-164} drops by $19.51$~pp from $89.63\%$ to $70.12\%$.
A bounded greedy-decoding probe on the first $100$ molecules of frozen \texttt{VAL-500} compares a closed-thinking direct prefix with an open \texttt{<think>} prefix under output caps of $128$ and $4{,}096$ tokens, respectively, without a reasoning-effort parameter.
Direct decoding yields $100/100$ complete five-property predictions, $0.5736$~kcal/mol energy MAE, and $73.5$ generated tokens per query; open-thinking yields $41/100$ complete predictions with $1.0531$~kcal/mol MAE on those $41$ molecules.
This coverage drop under the bounded settings does not establish a matched-support accuracy decline, a loss of general reasoning, or where geometric computation occurs inside the network; the archived summary lacks a per-item common-$41$ comparison.

\begin{table}[htbp]
    \centering
    \caption{Cross-domain comparison of single-pass token accounting (across the 1,818 matched Stage~I--III primary queries) and domain accuracy (\Cref{tab:quantum,tab:protein,tab:phase_main}) across zero-shot symbolic LLMs, dedicated Stage~I--III ATOM-27B specialists, and one Unified ATOM-27B checkpoint.
    Inference modes are labeled explicitly next to protein folding scores: single-pass token counts ($791$~tok/query) apply to 1-pass pure-3D $\Delta G$ ($0.8815$ specialist, $1.1762$ unified), whereas 3-pass $\Delta G$ ($0.8491$ specialist, $0.9555$ unified) combines three views ($2{,}611$~tok/query for specialist); direct $\Delta\Delta G$ is always 1-pass.
    On \texttt{Clean-1000}, both ATOM checkpoints and GPT-6 Astra cover all $1{,}000/1{,}000$ molecules vs.\ $927/1{,}000$ for Qwen3.8-27B (matched 927-case intersection: $0.7067$ specialist vs.\ $0.9477$~kcal/mol unified; \Cref{tab:quantum_common}); Stage~II valid supports are $303/364$ \& $214/267$ for Qwen3.8-27B and $364/364$ \& $267/267$ for GPT-6 Astra and ATOM.}
    \label{tab:unified}
    \resizebox{\textwidth}{!}{%
    \begin{tabular}{llcccc}
        \toprule
        \textbf{Domain / Dimension} & \textbf{Metric} & \textbf{Qwen3.8-27B} & \textbf{GPT-6 Astra} & \textbf{Task-Specific ATOM-27B} & \textbf{Unified ATOM-27B} \\
         &  & ($128\text{k}$ \texttt{xhigh}) & ($128\text{k}$ \texttt{high}) & (Separate Specialists) & (Single Checkpoint) \\
        \midrule
        \multicolumn{6}{l}{\textit{Single-Pass Token Accounting Across $1{,}818$ Matched Stage~I--III Queries (No Thinking on ATOM)}} \\
        Matched $1{,}818$-Query Suite & Total In $+$ Out Tokens ($\downarrow$) & 101.09M & 14.31M & \textbf{1.04M} & 1.09M \\
        Mean 1-Pass Query Tokens & Quantum (927) / Protein (364) / Phase (527) ($\downarrow$) & 51.5k / 67.2k / 54.8k & 8.2k / 12.3k / 4.3k & \textbf{338 / 791 / 840} & \textbf{338} / \textbf{791} / 919 \\
        Prompt / Decode Split & Mean In / Out Tokens per Query ($\downarrow$) & 3,691 / 51,915 & 2,763 / 5,108 & \textbf{488 / 86} & 511 / \textbf{86} \\
        \midrule
        \multicolumn{6}{l}{\textit{Core Physical Regimes: Single Unified Checkpoint vs.\ Standalone Domain Specialists}} \\
        Quantum Energy (\texttt{Clean-1000}) & Total / Per-Atom $E$ MAE (kcal/mol $\downarrow$) & 25.3104 / 0.6248 & 21.1924 / 0.4890 & \textbf{0.6896 / 0.0165} & 0.9218 / 0.0229 \\
        Quantum Electronic (\texttt{Clean-1000}) & HOMO / LUMO (kcal/mol) / Dip.\ (a.u.\ $\downarrow$) & 53.9011 / 22.6705 / 0.5301 & 4.3771 / 4.8040 / 0.3439 & \textbf{0.4477 / 0.5142 / 0.0213} & 0.5258 / 0.5795 / 0.0256 \\
        Protein Folding (\texttt{BioEmu-364}) & All-364 $\Delta G$: 3-Pass [1-Pass] (kcal/mol $\downarrow$) & 2.8603 (1-pass, 303/364) & 1.0940 (1-pass) & \textbf{0.8491 [0.8815]} & 0.9555 [1.1762] \\
        Protein Mutation (\texttt{BioEmu-364}) & 267-Pair Direct $\Delta\Delta G$, 1-Pass (kcal/mol $\downarrow$) & 0.9544 (214/267) & 0.7255 & \textbf{0.5627} & 0.5921 \\
        Silicate Thermo (\texttt{HP-6}) & $S_{298}$ / $B_0$ Err.\ / $\Delta G_{\text{rxn}}$ ($\downarrow$) & 6.85 / 21.8\% / 120.34 & Excluded$^\dagger$ & 1.17 / 29.9\% / 37.53 & \textbf{1.10 / 15.3\% / 30.49} \\
        Polymorphs \& T4 (\texttt{Phase-TIP}) & $\text{SiO}_2$ U32 Acc.\ ($\uparrow$) / T4 ($\downarrow$) & 62.5\% / 10.56 (40/50)$^{\text{a}}$ & Excluded$^\dagger$ & \textbf{90.6\% / 2.72} (49/50)$^{\text{a}}$ & 81.3\% / 5.16 (50/50)$^{\text{a}}$ \\
        \bottomrule
    \end{tabular}%
    }
    \par\vspace{2pt}
    \begin{minipage}{0.98\textwidth}\footnotesize
    $^\dagger$\mbox{\texttt{GPT-6 Astra}} is excluded from Phase-TIP accuracy rows due to published-table reproduction on identifiable formulas paired with $0/144$ reaction and $0/8$ boundary predictions (\Cref{subsec:verify_phase}), while its $527$ phase queries remain in the $1{,}818$-query token ledger.
    $^{\text{a}}$On the $39/50$ T4 cases valid across \texttt{Qwen3.8-27B}, \texttt{Task-Specific ATOM-27B}, and \texttt{Unified ATOM-27B}, MAEs are $10.4728$, \textbf{3.0953}, and $5.5912$~wt\%, respectively.
    \end{minipage}
\end{table}

\begin{table}[htbp]
    \centering
    \caption{Symmetry checks in the hybrid 16-full / 48-linear-attention Qwen3.8-27B backbone comparing non-canonicalized atom order (canonical frame + native dataset atom order), 256-GPU stochastic permutation augmentation (\texttt{Unified-Perm}, 983 steps), and deterministic three-domain canonicalization (\texttt{CC-DFS-3D}, \texttt{PC-Seq-3D}, and non-idealized \texttt{Mat2Seq + 6.0~\AA} supercells; \Cref{app:compiler}).
    Model-inference checks (row 1, and row 2 col 1; see \Cref{tab:prot_val_ablation} for the $0.9688$ unperturbed control setting) measure prediction MAE/drift directly; preprocessing checks (rows 2--3 col 3) verify frontend token sequences and float32 rotary positions within stated tolerances rather than end-to-end logits.}
    \label{tab:invariance_duel}
    \resizebox{\textwidth}{!}{%
    \begin{tabular}{llccc}
        \toprule
        \textbf{Symmetry Regime} & \textbf{Applied Transformations} & \textbf{Non-Canonical Atom Order} & \textbf{\texttt{Unified-Perm} (Aug.\ Only)} & \textbf{Canonical \texttt{Unified ATOM-27B}} \\
        \midrule
        Quantum Molecules & $\mathrm{SO}(3) \times S_N$ (Random / Reverse / $\mathrm{SO}(3){\times}S_N$) & $0.4879 \to 301.16$ / $127.24$ / $327.37$ ($200$-Mol.) & $0.6177 \to 1.65\text{--}1.71$ / $10.96$ ($500$-Mol.) & \textbf{0.5440 (0.0000 GPU drift; $200$-Mol.)} \\
        All-Atom Proteins & Coupled $\mathrm{SO}(3) \times$ Global $S_N$ & $0.9688 \to 1.0469$ $\Delta G$ ($322$-Prot.\ Val) & Order-dependent 1D state & \textbf{0/32 frontend token diff (max RoPE $1.5{\times}10^{-5}$)} \\
        Periodic Crystals & Supercell, $\mathrm{SO}(3)$ \& $S_{N'}$ transforms & Cell- \& index-order dependent & Supercell-multiplicity sensitive & \textbf{0/1,734 frontend token diff (max RoPE $6.5{\times}10^{-4}$)} \\
        \bottomrule
    \end{tabular}%
    }
\end{table}

\begin{table}[htbp]
    \centering
    \caption{General foundation benchmark suite across 2,645 held-out problems (2,425 scorable problems after excluding 220 unsupported \texttt{IFEval} prompts; 2,945 total requests with paired \texttt{GSM8K-300} \texttt{direct} and \texttt{xhigh} evaluations; \Cref{app:grading}) comparing the pretrained Qwen3.8-27B reference against the single post-trained Unified ATOM-27B checkpoint.}
    \label{tab:retention_think}
    \resizebox{\textwidth}{!}{%
    \begin{tabular}{lccccc}
        \toprule
        \textbf{Model Checkpoint} & \textbf{\texttt{MMLU-1140}} & \textbf{\texttt{IFEval} subset (321/541$^\dagger$)} & \textbf{\texttt{GSM8K-300}} & \textbf{\texttt{HumanEval-164}} & \textbf{\texttt{MATH-500}} \\
         & (57 Subj.\ $\uparrow$) & (Prompt / Inst.\ $\uparrow$) & (\texttt{direct} $\to$ \texttt{xhigh} $\uparrow$) & (Pass@1 $\uparrow$) & (Acc.\ $\uparrow$) \\
        \midrule
        Base \texttt{Qwen3.8-27B} (Pretrained Reference) & 89.21\% & 90.65\% / 90.13\% & 58.33\% $\to$ 96.67\% & 89.63\% & 91.00\% \\
        Unified \texttt{ATOM-27B} (Disjoint Replay Post-Training) & 83.07\% & 80.37\% / 81.82\% & 50.00\% $\to$ 94.67\% & 70.12\% & 73.20\%$^\ddagger$ \\
        \bottomrule
    \end{tabular}%
    }
    \par\vspace{2pt}
    \begin{minipage}{0.98\textwidth}\footnotesize
    $^\dagger$A custom $10$-rule verifier scores $321/541$ prompts and $385/834$ constraints, rejecting empty final answers (\Cref{app:grading}); these are not official full-IFEval scores.
    Prompt pass requires all supported constraints to pass, while unsupported constraints remain unscored.
    Base \texttt{Qwen3.8-27B} passes $291/321$ prompts and $347/385$ constraints; \texttt{Unified ATOM-27B} passes $258/321$ prompts and $315/385$ constraints.
    $^\ddagger$$366/500$ across all $500$ problems with one timed-out trace scored as incorrect ($73.35\%$ on $499$ completed).
    \end{minipage}
\end{table}

\FloatBarrier
\section{Discussion and Limitations}
\label{sec:limitations}

\subsection{What a Shared Interface Enables}
\label{subsec:non_arch}

The common thread across the tasks studied here is the geometric input rather than the quantity being predicted.
For a protein mutation, the model compares a local environment with a reference structure and returns a free-energy difference (\Cref{subsec:verify_protein}).
For silica, it chooses among candidate crystal structures at specified temperatures and pressures (\Cref{subsec:verify_phase}).
ATOM handles both settings by changing the structures, instructions, and output format while keeping the same attention layers and vocabulary head (\Cref{subsec:core_method,app:prompt_examples}).
In the broader atomistic modeling landscape, universal interatomic potentials and generative representations such as MACE-MP~\citep{batatia2025macemp}, MatterSim~\citep{yang2024mattersim}, Orb~\citep{neumann2024orb}, SevenNet~\citep{park2024sevennet}, Zatom-1~\citep{morehead2026zatom}, and Uni-Mol~\citep{zhou2023unimol} unify physical prediction across chemical systems within dedicated geometric architectures, whereas text-serialized crystal generators~\citep{antunes2024crystallm} and invariant structural tokenizers~\citep{yan2024mat2seq,li2025geo2seq} map structures into discrete symbol streams.
Other multimodal approaches connect language models to geometry through external 3D encoders and cross-modal projectors~\citep{li20243dmolm,edamadaka2026alm} or dedicated hybrid blocks: AMMAS~\citep{ammas2027} makes a complementary contribution by interleaving shared Transformer layers with modality-expert layers to co-evolve text and continuous 3D representations for small-molecule modeling and language-guided conformational editing, while Nahual~\citep{cheng2026nahual} interleaves text and atoms in a causal decoder with modality-specific projections and feed-forward layers.
By contrast, ATOM avoids introducing new modality-specific layers outside the pretrained backbone: it preserves the backbone's Transformer layer architecture and routes atomic coordinates across molecules, proteins, and crystals directly through the existing attention layers so that coordinates and language function together within one model (\Cref{sec:approach}).

Compared with writing coordinates as text, the clearest practical advantage of ATOM is training throughput within a fixed compute budget (\Cref{subsec:repr_efficiency} and \Cref{fig:compute_scaling}).
Because each atom occupies a single token rather than a string of digits, a given budget covers many more optimizer steps on large structures such as untrimmed all-atom proteins (\Cref{tab:duel_text3d}).
The equal-step phase comparison shows why this efficiency matters even when per-step accuracy is mixed (\Cref{app:step_scaling} and \Cref{tab:text3d_phase_samestep}).
At matched step counts, ATOM performs better on anonymized multi-crystal comparisons such as polymorph grids and four-phase silicate reactions, whereas \texttt{Text3D} performs better on the broader formula-labeled validation reaction set and several explicit-header single-crystal properties.
These patterns suggest that compact 3D tokens are particularly helpful when comparing multiple candidate structures within one prompt, while shorter sequences remain practically valuable even when they do not uniformly improve accuracy at a fixed step count.
Because this comparison changes tokenization, rotary positions, and attention masking together, it reflects the full interface rather than rotary encoding in isolation (\Cref{subsec:repr_efficiency}).

Sharing an input interface also does not remove the importance of how a scientific question is posed.
On the protein validation set at the halved learning rate, asking directly for the mutation-induced shift on pocket examples yielded lower $\Delta\Delta G$ error than requesting both absolute and relative free energies together (\Cref{app:protein_laws} and \Cref{tab:prot_val_ablation}).
On the phase validation set at the original learning rate, predicting the stable reaction side before the free-energy magnitude improved both direction accuracy and magnitude error on silicate reactions (\Cref{app:phase_ablation} and \Cref{tab:phase_val_ablation}).
These observations suggest that how targets are formulated and ordered deserves as much attention as how atomic geometry is encoded.

\subsection{Sharing Weights Across Tasks}
\label{subsec:sharing_weights}

Moving from a shared interface to a single shared checkpoint introduces clear trade-offs (\Cref{subsec:stage4_unify}).
Relative to the phase specialist, the unified checkpoint achieved lower aggregate error on held-out silicate reactions and bulk moduli while improving on three of the six individual products (\Cref{tab:unified} and \Cref{app:phase_protocol}), yet was less accurate on silica phase classification and coexisting melt and mineral compositions (\Cref{tab:unified}).
Even within a single domain, whether shared or specialized weights are preferable therefore depends on the observable of interest.
The unified checkpoint also had higher molecular energy and protein folding errors, the latter under both single-pass and three-view inference (\Cref{tab:unified}).
Because unified training simultaneously changed preprocessing, data mixtures, and checkpoint selection (\Cref{subsec:stage4_unify,app:training_protocol}), these gains and losses demonstrate the feasibility of consolidation rather than isolating positive or negative cross-domain transfer.

A similar tension appears on general language benchmarks.
Even with general-purpose data mixed into post-training, the unified checkpoint scored below the pretrained base model on every general benchmark we evaluated (\Cref{tab:retention_think} and \Cref{app:grading}).
The decline was modest on \texttt{GSM8K}~\citep{cobbe2021gsm8k} with extended reasoning, but substantial on \texttt{MATH-500}~\citep{hendrycks2021math,lightman2024verify} and \texttt{HumanEval}~\citep{chen2021humaneval}.
Although omitting decoupled replay collapsed reasoning-trace closure on our general validation monitor (\Cref{app:training_protocol}), we did not run a matched no-replay ablation of the final consolidation schedule on the held-out suite and therefore cannot quantify how much replay mitigated forgetting.
For scientific applications that combine property prediction with mathematical derivations or code generation, preserving these general capabilities remains an unresolved challenge.

\subsection{Limitations and Open Questions}
\label{subsec:horizons}

The most fundamental limitations of this study stem from compute and data scale.
Limited by available resources, we evaluated post-training only on a relatively small 27B backbone, \texttt{Qwen3.8-27B}~\citep{qwen2026qwen38} (\Cref{sec:verification}).
We could not test how the ATOM interface scales to trillion-parameter foundation models, nor how it behaves when atomic geometry is included during large-scale pretraining.
For the same reason, we could not test whether cross-domain capabilities emerge when training and evaluation expand beyond our three selected regimes (\Cref{tab:corpus}) to a large and diverse collection of tasks across the physical sciences.
Whether scaling both model size and task diversity softens the consolidation and capability-retention trade-offs observed here (\Cref{subsec:stage4_unify} and \Cref{tab:unified,tab:retention_think}), or enables meaningful transfer across scientific domains, remains an open empirical question.

Even within the scope of our current experiments, how post-trained checkpoints use geometric information remains nuanced.
With redundant sequence identifiers omitted from 3D prompts (\Cref{subsec:core_method}), collapsing all atomic rotary coordinates to a single point on the final Stage~II protein specialist substantially degrades validation accuracy, increasing $\Delta G$ MAE from $0.9688$ to $1.3441$~kcal/mol and direct $\Delta\Delta G$ MAE from $0.6091$ to $0.8645$~kcal/mol (\Cref{app:forensics} and \Cref{tab:final_prot_geom_probe}).
This degradation confirms active reliance on continuous spatial geometry.
At the same time, scrambling atom-to-coordinate assignments within the preserved 3D point cloud perturbs individual predictions by $0.64$ and $0.33$~kcal/mol on average, yet leaves aggregate validation MAE nearly unchanged at $0.9720$ and $0.6261$~kcal/mol (\Cref{tab:final_prot_geom_probe}).
Under bounded post-training, the specialist therefore appears to rely primarily on continuous spatial spread and local pocket packing alongside retained element and substitution tokens, without enforcing strict atom-by-atom coordinate matching.
Whether coordinate-denoising objectives or large-scale 3D pretraining can sharpen element-specific local contact sensitivity is still unclear.
In addition, analogous coordinate-collapse probes were not executed on the final molecular, crystal, or unified checkpoints, where prompts still supply informative chemical formulas or lattice headers (\Cref{app:forensics,app:phase_protocol}).
Finally, because our evaluations rely on prepared prompt templates and fixed JSON output schemas (\Cref{sec:intro,app:prompt_examples}), generalization to paraphrased or free-form scientific instructions has not been tested.

Our results also highlight architectural and methodological limits of post-training a hybrid language backbone (\Cref{subsec:core_method,subsec:symmetry_analysis}).
In \texttt{Qwen3.8-27B}~\citep{qwen2026qwen38}, the $16$ full-attention layers operate on relative interatomic displacements (\Cref{eq:rope_isomorphism}), whereas the $48$ Gated DeltaNet layers~\citep{yang2025gateddeltanet} process tokens sequentially.
Randomly permuting atoms without altering molecular geometry increases the uncanonicalized Stage~I specialist's energy MAE by more than $600\times$, from $0.4879$ to $301.16$~kcal/mol (\Cref{subsec:stage4_unify} and \Cref{tab:invariance_duel}).
This sensitivity indicates that native SDF depth-first traversal implicitly supplies local covalent-graph adjacency whose disruption breaks both learned local token patterns and sequential state recurrences.
Under a short post-training budget, stochastic permutation augmentation (\texttt{Unified-Perm}) substantially reduced random-order error without eliminating order sensitivity, whereas deterministic canonical ordering eliminated observed prediction drift on the evaluated $200$-molecule panel at reported precision (\Cref{tab:invariance_duel}).
On proteins and crystals, however, the corresponding symmetry checks verified frontend token and rotary-position stability within stated floating-point tolerances rather than end-to-end prediction invariance (\Cref{tab:invariance_duel} and \Cref{app:compiler}).
Extending ATOM to continuous dynamical trajectories would further require persistent atom indexing and consistent reference frames across snapshots, since per-frame canonicalization can jump discontinuously near symmetry or cell boundaries (\Cref{subsec:symmetry_analysis}).
Resource limits likewise restricted repeated runs across random seeds, broader hyperparameter searches, and matched controls across training protocols (\Cref{sec:verification,app:training_protocol}).

Finally, even predictions that capture a qualitative physical trend can violate an exact constraint.
For example, reversing a reaction should negate $\Delta G_{\text{rxn}}$ without changing its magnitude.
For the $2\times$ single-crystal phase checkpoint trained at half the learning rate, the raw predictions changed sign at $92.7\%$ of the $604$ validation state points, yet the mean antisymmetry residual was $72.68$~meV/atom (\Cref{app:phase_ablation}).
More generally, performance on scalar prediction and phase classification alone does not establish that a model has learned a consistent thermodynamic potential or can reproduce equilibrium ensembles or stable dynamics.
Tests of physical consistency could help assess what a language model learns from direct exposure to atomic geometry (\Cref{sec:intro} and \Cref{fig:hero}a).
Physical simulators could provide both training examples and reference predictions for such tests (\Cref{fig:hero}c).
The broader question remaining open is whether increasing the scale and diversity of 3D structures seen during joint pretraining helps language models apply physical principles learned from text to unfamiliar atomic arrangements.

\section{Conclusion}
\label{sec:conclusion}

ATOM provides a simple shared interface that enables a pretrained language model to process continuous atomic coordinates alongside structured scientific instructions through its existing attention layers.
Across molecules, proteins, and crystals, representing each atom with a single element token and a continuous rotary position reduces training cost per step relative to coordinate text.
The same interface supports both domain specialists and a single unified checkpoint across all three domains, though sharing weights introduces clear task-dependent trade-offs and degrades performance on mathematical and coding benchmarks.
Within the model and task scales tested here, ATOM shows a practical way for coordinates and language to function together inside one backbone, while leaving its scaling to trillion-parameter models and broad cross-domain task mixtures as open questions for future work.

\clearpage
\bibliographystyle{plainnat}
\bibliography{main}

\clearpage
\beginappendix
\section{Proof of Proposition 1}
\label{app:symmetry_proof}

We prove parts (i), (ii), and (iii) of Proposition~1 (\Cref{subsec:symmetry_analysis}) for an $N$-atom finite structure block $S = (\mathbf{Z}, \mathbf{R}, \varnothing)$ interleaved between fixed prefix text ($0, \dots, p_0 - 1$) and causal suffix text ($p_{\text{suffix}}, p_{\text{suffix}} + 1, \dots$).

\textbf{Translation, Common Position-Shift, and $\mathrm{SO}(3)$ Invariance with Orientation Preservation.}
Let $\mathbf{R}' = \mathbf{R}\mathbf{Q}^\top + \mathbf{1}_N\mathbf{b}^\top$ for any global translation $\mathbf{b} \in \mathbb{R}^3$, all-ones vector $\mathbf{1}_N \in \mathbb{R}^N$, and proper rotation $\mathbf{Q} \in \mathrm{SO}(3)$ ($\det \mathbf{Q} = +1$), with fixed atom-attached positive normalized weights $w_i > 0$ ($\sum_{i=1}^N w_i = 1$, using atomic masses for the Stage~I molecular specialist or uniform weights $1/N$ for unified molecules and proteins).
The weighted centroid transforms equivariantly as $\bar{\mathbf{r}}' = \sum_{i=1}^N w_i (\mathbf{Q}\mathbf{r}_i + \mathbf{b}) = \mathbf{Q}\bar{\mathbf{r}} + \mathbf{b}$, so centered rows satisfy $\mathbf{R}' - \mathbf{1}_N\bar{\mathbf{r}}'^\top = (\mathbf{R} - \mathbf{1}_N\bar{\mathbf{r}}^\top)\mathbf{Q}^\top$, eliminating $\mathbf{b}$ identically.
Consequently, the weighted inertia tensor transforms by orthogonal congruence as $\mathbf{I}' = \mathbf{Q}\mathbf{I}\mathbf{Q}^\top$, preserving the distinct eigenvalues $\lambda_1 < \lambda_2 < \lambda_3$ and mapping each unit eigenvector to $\mathbf{u}'_a = \pm \mathbf{Q}\mathbf{u}_a$.
Because projections onto $\mathbf{Q}\mathbf{u}_a$ equal $(\mathbf{r}_i - \bar{\mathbf{r}})^\top \mathbf{Q}^\top (\mathbf{Q}\mathbf{u}_a) = (\mathbf{r}_i - \bar{\mathbf{r}})^\top \mathbf{u}_a$ and the unique maximum-magnitude projections along axes $1$ and $2$ are non-zero, orienting each of the first two axes so its largest-magnitude projection is positive selects $\mathbf{u}'_1 = \mathbf{Q}\mathbf{u}_1$ and $\mathbf{u}'_2 = \mathbf{Q}\mathbf{u}_2$, while $\det \mathbf{Q} = +1$ gives $\mathbf{u}'_3 = \mathbf{u}'_1 \times \mathbf{u}'_2 = \mathbf{Q}(\mathbf{u}_1 \times \mathbf{u}_2) = \mathbf{Q}\mathbf{u}_3$.
Hence $\mathbf{U}(\mathbf{R}') = \mathbf{Q}\mathbf{U}(\mathbf{R})$ and $\tilde{\mathbf{R}}' = (\mathbf{R}' - \mathbf{1}_N\bar{\mathbf{r}}'^\top)\mathbf{U}(\mathbf{R}') = (\mathbf{R} - \mathbf{1}_N\bar{\mathbf{r}}^\top)\mathbf{Q}^\top\mathbf{Q}\mathbf{U}(\mathbf{R}) = \tilde{\mathbf{R}}$.
Under an improper reflection ($\mathbf{R}'' = -\mathbf{R}$, $\det = -1$), any proper frame $\mathbf{U} \in \mathrm{SO}(3)$ preserves orientation relative to $\tilde{\mathbf{R}}$, mapping non-superimposable chiral enantiomers to distinct canonical coordinates, which permits downstream discrimination without guaranteeing distinct logits for an arbitrary readout such as a constant function.
For any common integer shift $\Delta \in \mathbb{Z}$ applied simultaneously to all prefix, atomic, and suffix positions ($p \mapsto p + \Delta$ with tokens and attention mask fixed), every pairwise position difference $\mathbf{p}_a - \mathbf{p}_b$ in \Cref{eq:rope_isomorphism} is unchanged identically, proving (i) and (ii).
If instead $p_0$ is shifted by an integer alone while prefix positions $t$ remain fixed, subtracting \Cref{eq:phase_routing} still cancels $p_0$ in atom--atom differences ($\mathbf{p}_{\text{atom}, i} - \mathbf{p}_{\text{atom}, j} = s\Delta\tilde{\mathbf{r}}_{ij}$) and suffix--atom differences ($(p_{\text{suffix}} + k)\mathbf{1}_3 - \mathbf{p}_{\text{atom}, i}$ for $k \in \mathbb{Z}_{\ge 0}$ via $\lfloor p_0 + x \rfloor - p_0 = \lfloor x \rfloor$), while atom--prefix differences retain $(p_0 - t + R_{\min})\mathbf{1}_3 + s\tilde{\mathbf{r}}_i$ and therefore depend on prefix length rather than being invariant to $p_0$.

\textbf{Intra-Block $S_N$-Permutation Invariance.}
Let $\pi \in S_N$ permute the $N$ atoms within the structure block: $(\mathbf{Z}^\pi, \mathbf{R}^\pi)_i = (Z_{\pi(i)}, \mathbf{r}_{\pi(i)})$.
Because $\bar{\mathbf{r}}$, $\mathbf{I}$, $\max_i |\tilde{r}_{i,\alpha}|$, $R_{\min} = \max(0, -\min_{k,\alpha} s\tilde{r}_{k,\alpha})$, and $p_{\text{suffix}}$ are symmetric reductions over the atom set, $\mathbf{U}(\mathbf{R}^\pi) = \mathbf{U}(\mathbf{R})$, $\tilde{\mathbf{r}}^\pi_i = \tilde{\mathbf{r}}_{\pi(i)}$, and $\mathbf{p}^\pi_{\text{atom}, i} = \mathbf{p}_{\text{atom}, \pi(i)}$, while all prefix and suffix rotary positions remain unchanged.
Suppose at the input of layer $\ell$, hidden states satisfy $\mathbf{h}^{(\ell),\pi}_{\text{pre}} = \mathbf{h}^{(\ell)}_{\text{pre}}$, $\mathbf{h}^{(\ell),\pi}_{\text{atom}, i} = \mathbf{h}^{(\ell)}_{\text{atom}, \pi(i)}$, and $\mathbf{h}^{(\ell),\pi}_{\text{suf}} = \mathbf{h}^{(\ell)}_{\text{suf}}$ (which holds at $\ell = 0$ by token lookup $v_{Z_{\pi(i)}}$).
Under the hybrid mask $M_{t\tau} = \mathbb{I}\big((\tau \le t) \lor (b_t = b_\tau \ge 0)\big)$: (a) prefix tokens do not attend to atom or suffix tokens; (b) atom $i$ attends to every prefix token $t < p_0$ with relative phase $(p_0 - t + R_{\min})\mathbf{1}_3 + s\tilde{\mathbf{r}}_{\pi(i)}$ (independent of slot $i$) and to all $N$ atoms bidirectionally with relative phase $s(\tilde{\mathbf{r}}_{\pi(i)} - \tilde{\mathbf{r}}_{\pi(j)})$, yielding $\operatorname{Attn}(\mathbf{h}^{(\ell),\pi})_{\text{atom}, i} = \operatorname{Attn}(\mathbf{h}^{(\ell)})_{\text{atom}, \pi(i)}$; and (c) each suffix token $u$ attends to fixed prefix and causal suffix tokens ($u' \le u$) alongside all $N$ atoms with relative phase $p_u\mathbf{1}_3 - \mathbf{p}_{\text{atom}, \pi(j)}$, leaving both the full softmax normalizer and the atom-weighted sum $\sum_{j=1}^N \alpha_{u,\pi(j)}\mathbf{v}_{\text{atom},\pi(j)} = \sum_{j=1}^N \alpha_{u,j}\mathbf{v}_{\text{atom},j}$ invariant to $\pi$.
Because token-wise RMSNorm, residual connections, feed-forward layers, and the output vocabulary projection commute with $\pi$, induction over $\ell$ proves exact $S_N$-invariance of all suffix hidden states and output logits.\hfill$\square$

\paragraph{Scope note.}
Proposition~1 characterizes a single non-degenerate finite structure block in exact real arithmetic inside a pure full-attention 3D-RoPE stack.
Practical LLM executions additionally involve finite-precision eigensolver tolerances near symmetric-top degeneracies, multi-block interval offsets, and order-sensitive 1D Gated DeltaNet layers in hybrid backbones such as \texttt{Qwen3.8-27B}, motivating the canonicalizer preprocessing checks and empirical GPU drift comparisons in \Cref{subsec:symmetry_analysis,subsec:stage4_unify}.

\section{Validation Coordinate-Perturbation Probe on the Final Stage~II Specialist}
\label{app:forensics}

To test whether omitting redundant 1D sequence strings (\Cref{subsec:core_method}) yields genuine reliance on continuous 3D coordinates in a locked final model, we evaluated the selected Stage~II specialist checkpoint (Step~$768$, EMA~$0.992$, single-prompt greedy decoding with $128$-token cap across $64$ ranks and zero test-set access) on the frozen $322$-protein validation pool ($322$ folding $\Delta G$ requests and $287$ relative-task requests, $280$ of which carry finite experimental $\Delta\Delta G$ labels, across $40$ and $36$ reference-scaffold clusters; \Cref{tab:final_prot_geom_probe}).
Holding element token IDs, token order, pocket membership, reserved rotary interval bounds, and explicit residue substitution labels fixed, we compared three coordinate conditions alongside an independent $609/609$ exact control-repeat check ($322 + 287$ requests): (i) unmodified \emph{Control} coordinates, (ii) \emph{Collapsed 3D}, which replaces every atomic 3D rotary position with the mean rotary position $\bar{\mathbf{p}}$ across unique structure coordinates so all interatomic relative displacements vanish ($\Delta\mathbf{p}_{ij} = \mathbf{0}$), and (iii) \emph{Permuted 3D}, which preserves the unique 3D coordinate point cloud while randomly permuting coordinate assignments across atoms (mapping duplicated pocket atoms consistently).
Collapsing 3D coordinates on the final Stage~II specialist degrades validation $\Delta G$ MAE from $0.9688$ to $1.3441$~kcal/mol ($\Delta\text{MAE} = +0.3752$~kcal/mol, $95\%$ scaffold-cluster bootstrap CI $[+0.1476, +0.5974]$, dropping $r$ from $0.410$ to $0.231$ with mean $|\Delta\hat{y}| = 1.2090$~kcal/mol) and degrades direct $\Delta\Delta G$ MAE from $0.6091$ to $0.8645$~kcal/mol ($\Delta\text{MAE} = +0.2554$~kcal/mol, $95\%$ CI $[+0.1170, +0.3808]$, mean $|\Delta\hat{y}| = 0.7308$~kcal/mol).
Permuting atom-to-coordinate assignments within the preserved point cloud shifts individual predictions substantially (mean $|\Delta\hat{y}| = 0.6383$ and $0.3345$~kcal/mol) while leaving aggregate MAE nearly unchanged ($0.9720$ and $0.6261$~kcal/mol; $\Delta\text{MAE} = +0.0032$ and $+0.0170$~kcal/mol, $95\%$ $\Delta\text{MAE}$ CIs $[-0.1376, +0.1344]$ and $[-0.0602, +0.0861]$), indicating that the specialist relies substantially on continuous 3D spatial spread alongside retained element/pocket tokens without enforcing strict atom-by-atom coordinate matching; analogous coordinate-collapse probes were not run on the final molecular, crystal, or unified checkpoints.

\begin{table}[htbp]
    \centering
    \caption{Saved validation-only coordinate-perturbation probe on the locked Stage~II protein specialist (Step 768, EMA 0.992; $100\%$ valid coverage across $322/322$ $\Delta G$ and $280/280$ finite-label $\Delta\Delta G$ cases; exact $609/609$ control-repeat match across $322$ $\Delta G$ and $287$ relative requests) holding element token order, pocket membership, and substitution metadata fixed.}
    \label{tab:final_prot_geom_probe}
    \resizebox{\textwidth}{!}{%
    \begin{tabular}{llcccc}
        \toprule
        \textbf{Validation Task} & \textbf{Metric} & \textbf{Control 3D} & \textbf{Permuted Point Cloud} & \textbf{Collapsed 3D ($\Delta\mathbf{p}_{ij}=\mathbf{0}$)} & \textbf{Collapsed $-$ Control (95\% CI)} \\
        \midrule
        Folding Stability ($n=322$) & $\Delta G$ MAE [kcal/mol $\downarrow$] ($r$ / $\rho$) & 0.9688 (0.410 / 0.406) & 0.9720 (0.391 / 0.380) & 1.3441 (0.231 / 0.202) & $+0.3752$ [$+0.1476, +0.5974$] \\
        Mutation Shift ($n=280$) & Direct $\Delta\Delta G$ MAE [kcal/mol $\downarrow$] ($r$ / $\rho$) & 0.6091 (0.596 / 0.590) & 0.6261 (0.631 / 0.600) & 0.8645 (0.592 / 0.540) & $+0.2554$ [$+0.1170, +0.3808$] \\
        \bottomrule
    \end{tabular}%
    }
\end{table}

\section{Molecular Test Panel Construction and Matched-Support Reporting}
\label{app:clean1000}

The ten-element PubChemQC corpus~\citep{nakata2017pubchemqc,nakata2023pubchemqcpm6} is partitioned at the shard level into $1{,}033$ training shards, $57$ validation shards ($565{,}956$ molecules), and $58$ held-out test shards ($580{,}000$ molecules).
From $10{,}324{,}417$ input training rows, training preparation excludes one zero-energy record and $44{,}988$ rows whose residual energies exceed $500$~kcal/mol, retaining $10{,}279{,}428$ training molecules and fitting elemental reference energies by ridge least squares with penalty $10^{-8}$; the packed shards store B3LYP/6-31G* single-point labels without recording the upstream geometry-optimization level.
Because stereoisomers and conformers can span shard boundaries, we filter all $580{,}000$ test rows against the $10{,}279{,}428$ training molecules using RDKit canonical non-isomeric SMILES connectivity keys and PubChem compound identifiers (CIDs).
This connectivity normalization strips atom-map indices, stereochemistry, and isotope labels and normalizes explicit hydrogens while preserving formal charge, bond order, aromaticity, and disconnected fragments; it does not collapse tautomers or Bemis\textendash Murcko scaffolds, audit validation-split overlap, or screen foundation-model pretraining corpora.
All source graphs parse cleanly: removing the $145{,}056$ test rows whose 2D connectivity appears in training leaves $434{,}944$ connectivity- and CID-disjoint test molecules.

\texttt{Clean-1000} retains $759$ training-disjoint molecules from the previously evaluated panel and replaces $241$ excluded molecules by filling the vacated slots in the original $20$ atom-count and element-composition strata.
Replacements are drawn from the $434{,}944$ eligible test rows under seed \texttt{2026121601}, requiring unique connectivity keys and compound identifiers without consulting model predictions or errors.
During the original five-epoch specialist run, four candidate checkpoints were evaluated before selecting the EMA checkpoint by greedy energy MAE on the $500$-molecule validation panel, and models, prompts, decoders, and checkpoints were not retuned on the reconstituted \texttt{Clean-1000} panel.
For step-wise compute-scaling curves in \Cref{subsec:repr_efficiency} and \Cref{app:step_scaling}, \texttt{Clean-759} denotes the fixed $759$-molecule subset of \texttt{Clean-1000} filtered retrospectively from saved intermediate test predictions, as matched independent validation predictions were not retained for the $3{,}000$-step \texttt{Text3D} and $6{,}000$-step ATOM pair.

AllScAIP predicts total energy only, whereas all other evaluated models predict all five properties.
Invalid or missing numeric outputs are excluded from MAE and RMSE over valid predictions, remain explicit in the $1{,}000$-case coverage denominator, and count as unsuccessful in within-threshold accuracy ($\le 1.0$~kcal/mol); finite outliers are never clipped or discarded.
The matched $927$-molecule intersection (\Cref{tab:quantum_common}) evaluates the exact subset of \texttt{Clean-1000} where every applicable model produces a valid output, supplementing full-panel reporting (\Cref{tab:quantum}).
Across all $1{,}000$ molecules, $90$th / $95$th / $99$th percentile absolute total-energy errors are $0.24 / 0.37 / 0.90$~kcal/mol for GemNet-OC, $0.50 / 0.83 / 2.77$ for ATOM-85M, $1.20 / 1.76 / 5.09$ for AllScAIP, $1.16 / 1.65 / 4.58$ for ATOM-27B, and $1.28 / 2.03 / 7.22$ for Unified ATOM-27B; extreme errors occur on shared strained high-residual structures (such as \texttt{CID~101129755} and \texttt{CID~86222524}, which rank among the top four errors across GemNet-OC, ATOM-85M, AllScAIP, and ATOM-27B, alongside \texttt{CID~14338984} at $97.93$~kcal/mol on ATOM-27B) rather than malformed JSON outputs.
API evaluations of \mbox{\texttt{GPT-6 Astra}} against the pinned endpoint recorded the date-matched model snapshots \texttt{gpt-6-astra-2026-09-03} and \texttt{gpt-6-astra-260903} across all $1{,}000/1{,}000$ \texttt{Clean-1000} molecules, $364/364$ \texttt{BioEmu-Test-364} proteins, and $527/527$ token-accounted \texttt{Phase-TIP-527} queries after retrying $20$ initial HTTP~429 rate-limited requests ($9$ molecular, $2$ protein, and $9$ phase) using verbatim frozen prompts and identical endpoint settings; date-matched labels do not independently verify identical remote weights.

\begin{table}[htbp]
    \centering
    \caption{Matched comparison on the same 927 molecules with valid predictions from every applicable method in Clean-1000.
    AllScAIP predicts energy only; the other six models share these same 927 identities for all five properties.
    Energy and orbital errors are in kcal/mol, per-atom energy error in kcal/mol/atom, and dipole error in a.u.; lower errors are better.}
    \label{tab:quantum_common}
    \resizebox{\textwidth}{!}{%
    \begin{tabular}{lcccccccc}
        \toprule
        \textbf{Model} & \textbf{$E$ MAE} & \textbf{$E$ RMSE} & \textbf{$E$/atom MAE} & \textbf{$\leq 1$ kcal/mol} & \textbf{HOMO} & \textbf{LUMO} & \textbf{Gap} & \textbf{Dipole} \\
        \midrule
        AllScAIP & 0.5902 & 1.3558 & 0.0144 & 86.2\% & --- & --- & --- & --- \\
        GemNet-OC & 0.1192 & 0.2891 & 0.0029 & 99.2\% & 0.1557 & 0.1483 & 0.2198 & 0.0068 \\
        Qwen3.8-27B & 25.3104 & 33.3858 & 0.6248 & 3.3\% & 53.9011 & 22.6705 & 44.6887 & 0.5301 \\
        GPT-6 Astra & 20.2237 & 26.3516 & 0.4799 & 4.0\% & 4.3730 & 4.7623 & 6.0527 & 0.3395 \\
        ATOM-27B & 0.7067 & 4.2286 & 0.0172 & 87.2\% & 0.4504 & 0.5315 & 0.7517 & 0.0213 \\
        Unified ATOM-27B & 0.9477 & 6.9912 & 0.0239 & 86.6\% & 0.5335 & 0.5831 & 0.8719 & 0.0257 \\
        ATOM-85M & 0.3002 & 1.1668 & 0.0074 & 96.3\% & 0.2496 & 0.2663 & 0.3774 & 0.0116 \\
        \bottomrule
    \end{tabular}%
    }
\end{table}

\begin{table}[htbp]
    \centering
    \caption{Coverage-aware energy summary on the entire 1,000-case panel.
    Per-atom MAE uses each method's valid answers; the within-threshold percentage always divides by 1,000, counting invalid answers as unsuccessful.}
    \label{tab:quantum_full_energy}
    \begin{tabular}{lccc}
        \toprule
        \textbf{Model} & \textbf{Valid / 1,000} & \textbf{$E$/atom MAE} & \textbf{$\leq 1$ kcal/mol / 1,000} \\
        \midrule
        AllScAIP & 1,000/1,000 & 0.0143 & 85.4\% \\
        GemNet-OC & 1,000/1,000 & 0.0029 & 99.2\% \\
        Qwen3.8-27B & 927/1,000 & 0.6248 & 3.1\% \\
        GPT-6 Astra & 1,000/1,000 & 0.4890 & 3.9\% \\
        ATOM-27B & 1,000/1,000 & 0.0165 & 87.2\% \\
        Unified ATOM-27B & 1,000/1,000 & 0.0229 & 86.6\% \\
        ATOM-85M & 1,000/1,000 & 0.0072 & 96.3\% \\
        \bottomrule
    \end{tabular}
\end{table}

\begin{table}[htbp]
    \centering
    \caption{Saved token accounting on the identical 927-case common-valid support.
    Output includes reasoning for symbolic LLMs and the end token for ATOM; thinking is disabled for ATOM.
    Counts are model-tokenizer specific, not FLOP or monetary cost estimates.}
    \label{tab:quantum_common_tokens}
    \begin{tabular}{lrrr}
        \toprule
        \textbf{Model} & \textbf{Input / Query} & \textbf{Output / Query} & \textbf{Total / Query} \\
        \midrule
        Qwen3.8-27B & 1,676.9 & 49,817.1 & 51,494.0 \\
        GPT-6 Astra & 1,293.0 & 6,876.2 & 8,169.2 \\
        ATOM-27B & 264.5 & 73.5 & 337.9 \\
        Unified ATOM-27B & 264.5 & 73.5 & 337.9 \\
        \bottomrule
    \end{tabular}
\end{table}

\FloatBarrier
\section{Molecular Coordinate Scaling, Target Units, and Decoding Probes}
\label{app:mol_ablation}

\textbf{Controlled $64$-GPU Coordinate-Encoding and Target-Unit Ablations.}
At Step $1{,}000$ ($1.02\text{M}$ pure-3D molecules, zero SMILES, batch size $1{,}024$), transitioning from unscaled principal-axis coordinates $(X_{\text{long}}, Y_{\text{mid}}, Z_{\text{thin}})$ at $s=1.0~\text{\normalfont\AA}^{-1}$ ($5.6748$~kcal/mol energy MAE) to scaled right-handed coordinates $(-Z_{\text{thin}}, Y_{\text{mid}}, X_{\text{long}})$ ($R_y(-90^\circ)$) at $s=12.0~\text{\normalfont\AA}^{-1}$ with natural $O(1)$ per-atom physical units lowered energy MAE by $18.4\%$ to $4.6332$~kcal/mol (a combined scale-and-axis-ordering change), whereas replacing natural physical units with dimensionless $z$-score targets under identical $s=12.0~\text{\normalfont\AA}^{-1}$ coordinates degraded energy MAE to $8.5637$~kcal/mol ($-45.9\%$ in favor of physical units; strict single-variable ablation).
In a controlled architecture comparison on an unfiltered shard-level split ($235$\textendash$246$ training epochs at $85\text{M}$ parameters), pure 3D-RoPE autoregressive digit-token generation achieved $0.2741$~kcal/mol energy MAE (HOMO $0.2360$, LUMO $0.2516$, dipole $0.0113$~a.u.) versus $0.2404$~kcal/mol (HOMO $0.2211$, LUMO $0.2363$, dipole $0.0093$~a.u.) for a continuous scalar regression-head control; because that regression-head control was evaluated prior to connectivity filtering, it is reported here only as a matched readout comparison rather than mixed into \texttt{Clean-1000} (\Cref{tab:quantum}).

\textbf{Inference Decoding and Klein Four-Group ($V_4$) Symmetry Probe.}
On converged three- and five-epoch ATOM-27B checkpoints, the saved validation probes compare single-pass greedy decoding, digit-level softmax expectation, coordinate jitter, and proper Klein $V_4$ principal-axis sign-flip ensembles on the $500$-molecule validation panel (\Cref{tab:mol_probe}).
The five-epoch EMA checkpoint has validation energy MAE $0.5417$~kcal/mol; its held-out test result is reported in \Cref{tab:quantum}.

\begin{table}[htbp]
    \centering
    \caption{Decoding strategies, Klein $V_4$ axis-flip probes, and epoch scaling on pure-3D ATOM-27B on the fixed 500-case validation panel.
    Test-set columns are omitted because the alternative decoders were evaluated only on validation.}
    \label{tab:mol_probe}
    \resizebox{\textwidth}{!}{%
    \begin{tabular}{llcc}
        \toprule
        \textbf{Checkpoint \& Decoding Strategy} & \textbf{Passes} & \textbf{Val Energy MAE} & \textbf{Val HOMO / Dip} \\
        \midrule
        3-Epoch Pure-3D $\cdot$ Softmax Digit Expectation & $1\times$ & 0.7376 & 0.4495 / 0.0248 \\
        3-Epoch Pure-3D $\cdot$ Klein $V_4$ Axis-Flip Mean & $4\times$ & 0.7051 & 0.4310 / 0.0244 \\
        3-Epoch Pure-3D $\cdot$ $0.015~\text{\AA}$ Coordinate Jitter & $4\times$ & 0.6907 & 0.4281 / 0.0239 \\
        3-Epoch Pure-3D $\cdot$ Canonical Greedy & $1\times$ & 0.6362 (0.0178/at) & 0.3973 / 0.0223 \\
        \midrule
        5-Epoch Pure-3D $\cdot$ Softmax Digit Expectation (EMA) & $1\times$ & 0.6313 (0.0164/at) & 0.4075 / 0.0226 \\
        5-Epoch Pure-3D $\cdot$ Canonical Greedy (Val-Selected EMA) & $1\times$ & \textbf{0.5417} (0.0143/at) & \textbf{0.3720 / 0.0201} \\
        \bottomrule
    \end{tabular}%
    }
\end{table}

\section{Validation-Only Protein Single-Variable Ablations}
\label{app:protein_laws}

Prior to evaluating \texttt{ATOM-27B} on \texttt{BioEmu-Test-364} (\Cref{subsec:verify_protein}), we conducted single-variable 768-step training comparisons from the five-epoch \texttt{PubChemQC} checkpoint evaluated exclusively on our isolated $322$-protein validation split ($322$ $\Delta G$ cases and $280$ paired $\Delta\Delta G$ cases across $40$ reference scaffolds; \Cref{tab:prot_val_ablation}).
After MMseqs2 threshold exclusion against $373$ test and $327$ validation target/reference sequences (yielding zero hits among $1{,}139$ curated literature queries~\citep{musil2026fireprotdb2}), the $394{,}661$ admitted MegaScale observations compile into $362{,}841$ native-3D $\Delta G$, $31{,}820$ sequence-only $\Delta G$, and $329{,}311$ pocket task views that share underlying experimental records.
Across the $768$-step schedule, training draws $679{,}808$ exposures across $605{,}569$ distinct $(\text{pool}, \text{item})$ members, including $45{,}522$ core $\Delta G$ draws and $180{,}092$ core pocket draws rewritten one-to-one to relative-only $\Delta\Delta G$ in the selected specialist.
Halving the backbone peak learning rate from $8 \times 10^{-6}$ to $4 \times 10^{-6}$ under globally normalized token-weighted cross-entropy lowered single-pass pure-3D validation $\Delta G$ MAE from $1.1923$ to $1.0979$~kcal/mol.
Replacing joint $(\Delta G, \Delta\Delta G)$ targets on mutated $6.0~\text{\AA}$ pockets with a decoupled relative-only $\Delta\Delta G$ output contract lowered validation $280$-pair $\Delta\Delta G$ MAE from $0.7581$ to $0.6104$~kcal/mol ($r = 0.595$, $\rho = 0.586$) and improved single-pass pure-3D $\Delta G$ MAE from $1.0979$ to $0.9670$~kcal/mol.
Sorting the $40$ validation scaffolds by the sequence of $F$ and assigning scaffold $i$ to fold $1 + (i \bmod 5)$ yields five-fold out-of-fold three-view MAE $0.8887$~kcal/mol (selecting weights $(0.5, 0.3, 0.2)$ on folds $1,3,4$ and $(0.5, 0.4, 0.1)$ on folds $2,5$, with packing capped at $0.20$ and zero affine rescaling); refitting the $0.1$-step simplex grid across all $322$ validation cases locks $(0.5, 0.3, 0.2)$ at $0.8811$~kcal/mol, whereas \texttt{Unified ATOM-27B} fits a $0.01$-step grid on the same $322$ validation cases to obtain $(0.43, 0.35, 0.22)$ at $0.9658$~kcal/mol.

\begin{table}[htbp]
    \centering
    \caption{Validation-only single-variable protein ablations on the isolated 322-protein validation split (322 $\Delta G$ cases, 280 $\Delta\Delta G$ pairs, EMA 0.992 checkpoints at Step 768).
    The selected checkpoint's $0.9670$~kcal/mol 1-pass $\Delta G$ MAE evaluates the frozen validation pool via padded $128$-rank decoding ($128$-token cap), whereas the $0.9688$~kcal/mol unperturbed controls use single-prompt $64$-rank decoding on the same frozen pool in \Cref{tab:final_prot_geom_probe} ($128$-token cap) and on recompiled control inputs in \Cref{tab:invariance_duel} ($96$-token cap).}
    \label{tab:prot_val_ablation}
    \resizebox{\textwidth}{!}{%
    \begin{tabular}{llcccc}
        \toprule
        \textbf{Validation Variant} & \textbf{Single-Variable Change ($768$ Steps, $128$ GPUs)} & \textbf{1-Pass 3D $\Delta G$ MAE} & \textbf{5-Fold OOF 3-Pass $\Delta G$} & \textbf{280-Pair $\Delta\Delta G$ MAE} & \textbf{$\Delta\Delta G$ $r$ / $\rho$} \\
        \midrule
        Filtered Pool (Joint, Full LR) & Filtered core pool, $\text{LR}=8\times 10^{-6}$, joint $(\Delta G, \Delta\Delta G)$ & 1.1512 & 0.9485 & 0.7426 & 0.535 / 0.476 \\
        Full Pool (Joint, Full LR) & Full experimental pool, $\text{LR}=8\times 10^{-6}$, joint $(\Delta G, \Delta\Delta G)$ & 1.1923 & 0.9128 & 0.7422 & 0.549 / 0.500 \\
        Halved Peak LR (Joint) & Halved peak $\text{LR}=4\times 10^{-6}$, joint $(\Delta G, \Delta\Delta G)$ & 1.0979 & 0.9437 & 0.7581 & 0.528 / 0.496 \\
        Decoupled $\Delta\Delta G$ + Halved LR (Selected) & Halved $\text{LR}=4\times 10^{-6}$, relative-only $\Delta\Delta G$ pocket contract & \textbf{0.9670} & \textbf{0.8887} & \textbf{0.6104} & \textbf{0.595 / 0.586} \\
        \bottomrule
    \end{tabular}%
    }
\end{table}

\section{Validation-Only Condensed-Matter Phase Ablations}
\label{app:phase_ablation}

Across $40{,}607$ training views and $11{,}513$ validation views ($149$ held-out crystal structure groups and $27$ held-out experimental source groups, monitored on $430$ fixed validation queries spanning $604$ all-source reaction states, $32$ \texttt{HP} silicate reaction states, $92$ entropies, $313$ heat capacities, $15$ bulk moduli, $129$ volumes, $320$ phase-grid points, and $427$ melt/mineral compositions), six controlled $983$-step ($6.2$-epoch) runs isolate three optimization factors (\Cref{tab:phase_val_ablation}):
\begin{enumerate}
    \item \textbf{Direction-first reaction output schema:} At full learning rate, emitting stable reaction side labels prior to numeric $\Delta G_{\text{rxn}}$ magnitudes reduces all-source validation reaction MAE by $41.7\%$ ($371.52 \to 216.78$~meV/atom; unrounded $371.5245 \to 216.7780$, $41.65\%$) and lifts \texttt{HP-32} validation reaction direction accuracy from $68.8\%$ to $93.8\%$ while lowering \texttt{HP-32} MAE from $83.28$ to $41.51$~meV/atom.
    \item \textbf{Conservative learning-rate scaling:} Halving the peak learning rate (selected on validation prior to evaluating \texttt{Phase-TIP}) raises $320$-point phase-grid accuracy from $14.4\%$ to $40.9\%$, lowers $S_{298}$ MAE to $3.83$, reduces transition-pressure $P_{\text{tr}}$ MAE to $3.05$~GPa, and lowers \texttt{HP-32} reaction MAE further from $41.51$ to $34.07$~meV/atom, with \texttt{HP-32} side accuracy moving from $93.8\%$ to $90.6\%$.
    \item \textbf{Coarse single-crystal pool weighting versus sparse $B_0$ coverage:} At full learning rate, upweighting the single-crystal pool by $2\times$ lowers terminal Raw validation $B_0$ MAE from $44.88$ to $28.20$~GPa ($r = 0.73$) and lifts $320$-point phase-grid accuracy from $14.4\%$ to $22.8\%$, while degrading \texttt{HP-32} side accuracy ($93.8\% \to 50.0\%$) and $P_{\text{tr}}$ ($3.90$~GPa on $6/6$ $\to 6.39$~GPa on $4/6$).
    At half learning rate, $2\times$ single-crystal weighting lowers Raw heat-capacity MAE to $1.93$, and $4\times$ weighting lowers all-source reaction MAE to $150.90$~meV/atom, \texttt{HP-32} reaction MAE to $27.52$~meV/atom, and composition MAE to $2.11$~wt\%, whereas $B_0$ MAE worsens ($45.47$ and $41.77$~GPa) because $B_0$ accounts for only $417$ records ($\sim\!5\%$ of single-crystal entries) so uniform pool upweighting predominantly amplifies calorimetric gradients.
\end{enumerate}

\textbf{Validation Reaction Antisymmetry and Single-State Probe.}
On the $604$ validation reaction state points (evaluated on the Step-$983$ EMA~$0.994$ checkpoint of the $2\times$ single-crystal half-learning-rate ablation, distinct from the $1\times$ Raw specialist selected for \texttt{Phase-TIP}, across $64$ ranks with $430/430$ exact control-repeat determinism and zero post-processing), swapping reactants and products produces opposite numeric $\widehat{\Delta G}_{\text{rxn}}$ signs on $560/604$ ($92.7\%$) state points with zero missing or zero-valued outputs ($534/604$ forward and $538/604$ reverse sign accuracy), forward MAE $144.52$~meV/atom, sign-flipped reverse MAE $158.40$~meV/atom, and mean $|\widehat{\Delta G}_{\text{fwd}} + \widehat{\Delta G}_{\text{rev}}| = 72.68$~meV/atom, while the separately emitted \texttt{stable\_side} field scores $534/604$ forward and $537/604$ reverse ($567/604$ opposite side labels, owing to $7$ reverse states where \texttt{stable\_side} and $\operatorname{sign}(\widehat{\Delta G}_{\text{rxn}})$ disagree); querying single $(T,P)$ states individually rather than multi-point grids yields $168.95$~meV/atom MAE ($518/604$ \texttt{stable\_side} accuracy).

\begin{table}[htbp]
    \centering
    \caption{Validation-only 983-step (6.2-epoch) condensed-matter phase ablations across the 430-query isolated validation monitor, with all six rows reported on terminal Step-983 Raw checkpoints for uniform comparison ($P_{\text{tr}}$ shows valid/expected counts; Direction-First + Halved LR omits one $200$~K single-crystal $C_p$ point and one $298$~K forward reaction state, leaving $312/313$ $C_p$ and $603/604$ $\Delta G_{\text{rxn}}$ states, and was selected for Phase-TIP prior to running the $2\times$ and $4\times$ single-crystal probes).}
    \label{tab:phase_val_ablation}
    \resizebox{\textwidth}{!}{%
    \begin{tabular}{llccccccc}
        \toprule
        \textbf{Validation Variant (Raw)} & \textbf{Configuration ($983$ Steps, $128$ GPUs)} & \textbf{$S_{298}$ / $C_p$} & \textbf{$B_0$ [GPa ($r$)]} & \textbf{All-Source $\Delta G_{\text{rxn}}$} & \textbf{HP-32 $\Delta G_{\text{rxn}}$ [Side]} & \textbf{Grid-320} & \textbf{$P_{\text{tr}}$} & \textbf{Comp-427} \\
        \midrule
        Value-First Schema & Full LR, $1\times$ single-crystal, value-before-side & 4.22 / 2.68 & 38.21 (0.33) & 371.52 & 83.28 [68.8\%] & 8.4\% & 4.15 (4/6) & 2.62 \\
        Direction-First Schema & Full LR, $1\times$ single-crystal, direction-first & 4.46 / 2.53 & 44.88 (0.09) & 216.78 & 41.51 [93.8\%] & 14.4\% & 3.90 (6/6) & 2.51 \\
        Single-Crystal $2\times$ (Full LR) & Full LR, $2\times$ single-crystal, direction-first & 4.57 / 2.59 & \textbf{28.20 (0.73)} & 169.34 & 61.18 [50.0\%] & 22.8\% & 6.39 (4/6) & 2.40 \\
        Direction-First + Halved LR (Selected) & Half LR, $1\times$ single-crystal, direction-first & \textbf{3.83} / 2.36 & 30.62 (0.53) & 189.92 & 34.07 [90.6\%] & \textbf{40.9\%} & \textbf{3.05 (6/6)} & 2.32 \\
        Single-Crystal $2\times$ + Halved LR & Half LR, $2\times$ single-crystal, direction-first & 4.02 / \textbf{1.93} & 45.47 (0.04) & 163.07 & 36.63 [\textbf{96.9\%}] & 40.3\% & 3.16 (6/6) & 2.31 \\
        Single-Crystal $4\times$ + Halved LR & Half LR, $4\times$ single-crystal, direction-first & 3.91 / 1.96 & 41.77 (0.16) & \textbf{150.90} & \textbf{27.52 [96.9\%]} & 40.6\% & 21.50 (6/6) & \textbf{2.11} \\
        \bottomrule
    \end{tabular}%
    }
\end{table}

\FloatBarrier
\section{Molecular Per-Step Trajectories and Equal-Step Phase Decomposition Against \texttt{Text3D}}
\label{app:step_scaling}

\begin{figure}[htbp]
    \centering
    \includegraphics[width=0.95\textwidth]{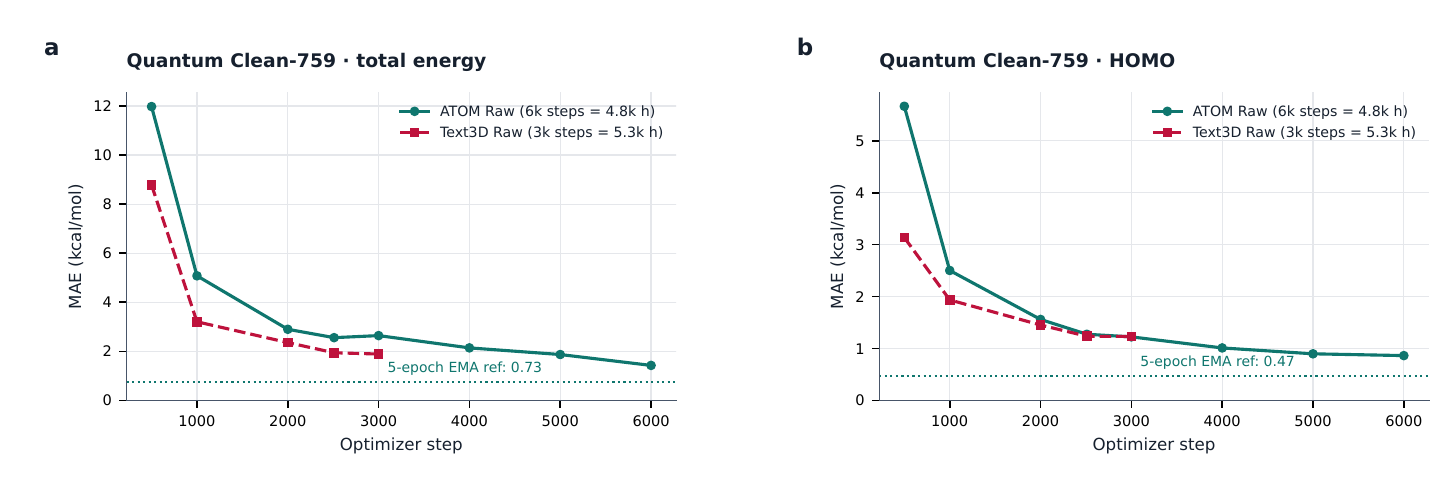}
    \caption{Per-step molecular trajectories on the strictly non-overlapping \texttt{Clean-759} subset ($n = 759/759$) comparing ATOM (Steps 500 to 6,000; $4{,}804.8$~GPU-hours) and coordinate-serialized Text3D (Steps 500 to 3,000; $5{,}326.5$~GPU-hours) under identical batch orders and per-step learning-rate schedules for (a) total energy MAE and (b) HOMO orbital MAE, with five-epoch ATOM EMA references on the same 759 molecules shown as dotted lines ($0.73$ and $0.47$~kcal/mol).}
    \label{fig:step_scaling}
\end{figure}

\Cref{fig:step_scaling} reports the step-indexed molecular trajectories corresponding to \Cref{subsec:repr_efficiency} on the $759$-molecule non-overlapping \texttt{Clean-759} subset.
At equal step~$500$ ($390.5$ vs.\ $906.6$~GPU-hours), coordinate-serialized \texttt{Text3D} starts lower in error ($8.7792$ vs.\ $11.9779$~kcal/mol total energy MAE), whereas under common pure-training compute caps ($906.6$, $1{,}798.8$, $3{,}570.4$, $4{,}467.0$, and $5{,}326.5$~GPU-hours), ATOM achieves lower total-energy, HOMO, LUMO, and gap MAE at all $5/5$ caps ($5.0861$ vs.\ $8.7792$~kcal/mol at Step~$1{,}000$ [$777.0$~GPU-hours] down to $1.4261$ vs.\ $1.8889$~kcal/mol and $0.8629$ vs.\ $1.2310$~kcal/mol HOMO at Step~$6{,}000$ [$4{,}804.8$~GPU-hours]), also overtaking \texttt{Text3D} on HOMO at equal Step~$3{,}000$ ($1.2235$ vs.\ $1.2310$~kcal/mol at $2{,}289.6$ vs.\ $5{,}326.5$~GPU-hours), while \texttt{Text3D} stops at Step~$3{,}000$ ($\sim\!0.60$~epoch) due to per-step cost and retains lower total-energy RMSE and dipole MAE at four pre-convergence caps.
For all-atom protein stability, \texttt{Text3D} crosses ATOM's complete $768$-step budget ($648.1$~GPU-hours) at Step~$41$ ($655.8$~GPU-hours) with no shared step checkpoints; at that common budget cap, \texttt{Text3D} produces near-constant predictions on the $322$-protein validation split ($\Delta G$ Pearson $r = 0.122$ vs.\ $0.395$ for the selected ATOM EMA checkpoint; $\Delta\Delta G$ MAE $1.5549$ vs.\ $0.6106$~kcal/mol, $r = 0.012$ vs.\ $0.612$) and yields $1.5899$ vs.\ $0.9128$~kcal/mol $\Delta G$ MAE on \texttt{BioEmu-Test-364} (\Cref{tab:duel_text3d}).

On condensed-matter phase equilibria (\Cref{tab:text3d_phase_samestep}), completing all $983$ steps requires $1{,}143.2$~GPU-hours for \texttt{Text3D} versus $365.7$~GPU-hours for ATOM ($3.13\times$ cost).
Each model returns $526/527$ valid JSON responses with one distinct failure: the canonical-order $\mathrm{Sc}$ solid--solid transition on ATOM and one $\mathrm{CaTiSiO_5}$ diffraction query on \texttt{Text3D}.
For the $18$ \texttt{HP-6} reaction requests, the embedded \texttt{transition\_pressure\_GPa} field has non-null reference roots in $[0.001, 15.0]$~GPa only on pyrope at $800$, $1{,}100$, and $1{,}400$~K and is scored directly on finite numeric JSON predictions in $[0, 200]$~GPa rather than inferred from predicted $\Delta G_{\text{rxn}}$ curves.
At equal step~$983$, the two interfaces trade advantages across sub-tasks: ATOM at $365.7$~GPU-hours achieves higher accuracy on anonymized same-formula polymorph grids ($40.9\%$ vs.\ $15.3\%$ on the $320$-state validation grid), lower MAE on $144$-state \texttt{HP-6} silicate reactions ($37.53$ vs.\ $51.32$~meV/atom) and anonymized solid--solid transitions ($558.1$ vs.\ $726.1$~K across $7$ common transitions; $75\%$ [$3/4$] vs.\ $50\%$ [$2/4$] candidate-swap consistency), and $3/3$ valid pyrope boundary pressures ($1.1333$~GPa MAE) versus $0/3$ valid outputs on \texttt{Text3D}.
Conversely, \texttt{Text3D} at $1{,}143.2$~GPU-hours ($3.13\times$ compute) achieves lower equal-step error on validation all-source reactions ($156.34$ vs.\ $189.92$~meV/atom), \texttt{Calorimetry-90} single-phase $S_{298}$ ($5.12$ vs.\ $6.45$), named $\text{CaCO}_3$ transition pressures ($1.31$ vs.\ $5.11$~GPa), and \texttt{HP-6} single-crystal $B_0$ and $V$ ($36.48$ vs.\ $39.96$~GPa; $0.479$ vs.\ $0.535~\text{\AA}^3$/atom, with tied $S_{298}=1.17$).

\begin{table}[htbp]
    \centering
    \caption{Equal-step (983 optimizer steps; 365.7 vs.\ 1,143.2 pure-training GPU-hours) condensed-matter phase comparison between ATOM and Text3D grouped by prompt structure.
    Both runs use single-pass greedy decoding from their terminal Raw checkpoints ($526/527$ valid JSON responses each on Phase-TIP, with distinct invalid items) over common valid supports.}
    \label{tab:text3d_phase_samestep}
    \resizebox{\textwidth}{!}{%
    \begin{tabular}{llccc}
        \toprule
        \textbf{Sub-Task Group} & \textbf{Observable (Common Support)} & \textbf{Prompt Structure} & \textbf{\texttt{ATOM} ($365.7$~h)} & \textbf{\texttt{Text3D} ($1{,}143.2$~h)} \\
        \midrule
        \multicolumn{5}{l}{\textit{A. Anonymized Same-Formula Polymorph \& Multi-Crystal Sub-Tasks}} \\
        Validation Polymorph Grid & Exact Polymorph Accuracy ($320/320$ $\uparrow$) & Anonymized polymorphs & \textbf{40.94\%} & 15.31\% \\
        \texttt{HP-6} Silicate Reactions & 4-Crystal $\Delta G_{\text{rxn}}$ MAE ($144/144$, meV/at $\downarrow$) & 4 crystals, high-$P,T$ & \textbf{37.53} & 51.32 \\
        \texttt{HP-6} Pyrope Boundary & Equilibrium $P_{\text{tr}}$ Coverage / MAE ($3$ temps) & 4 crystals, high-$P,T$ & \textbf{3/3 (1.13 GPa)} & 0/3 (---) \\
        Solid--Solid Polymorph $T_{\text{tr}}$ & $T_{\text{tr}}$ MAE ($7$ common, K $\downarrow$) / Swap Consist.\ ($\uparrow$) & Anonymized pair & \textbf{558.1 / 75.0\%} & 726.1 / 50.0\% \\
        $\text{SiO}_2$ 5-Polymorph Grid & Unseen-32 / Full-64 Accuracy ($\uparrow$) & 5 anonymized polymorphs & \textbf{90.63\%} / 87.50\% & 87.50\% / 87.50\% \\
        Mineral Assemblage \& T4 & Assemblage F1 ($28$ $\uparrow$) / T4 MAE ($49$, wt\% $\downarrow$) & Bulk comp.\ + crystals & \textbf{0.556 / 2.72} & 0.548 / 2.88 \\
        \texttt{COD} Diffraction EOS & High-$T,P$ Volume MAE ($185$ common, $\text{\AA}^3$/at $\downarrow$) & Ref.\ cell + $(T,P)$ & \textbf{1.360} & 1.390 \\
        \midrule
        \multicolumn{5}{l}{\textit{B. Unique-Formula and Explicit-Header Sub-Tasks}} \\
        Validation All-Source Reactions & Formula-Labeled $\Delta G_{\text{rxn}}$ ($603$ common, meV/at $\downarrow$) & Explicit formulas & 189.92 & \textbf{156.34} \\
        \texttt{Calorimetry-90} Single Solids & $S_{298}$ / $C_p$ MAE ($90/90$, $87.8\%$ unique formula $\downarrow$) & Formula + cell & 6.45 / 2.50 & \textbf{5.12 / 2.49} \\
        $\text{CaCO}_3$ Named Transition & $P_{\text{tr}}(T)$ MAE ($10/10$, named \texttt{CaCO3} text, GPa $\downarrow$) & Named formula + $T$ & 5.11 & \textbf{1.31} \\
        \texttt{HP-6} Single Crystals & $S_{298}$ / $B_0$ (GPa) / $V$ ($\text{\AA}^3$/at, $6$ unique formulas $\downarrow$) & Cell header + formula & 1.17 / 39.96 / 0.535 & 1.17 / \textbf{36.48 / 0.479} \\
        \bottomrule
    \end{tabular}%
    }
\end{table}

\FloatBarrier
\section{Example Task Prompts and Structured Outputs}
\label{app:prompt_examples}

To illustrate the prepared structured prompt templates and fixed JSON schemas evaluated in Stages~II and~III, as distinguished from arbitrary free-form prose or unseen output formats, \Cref{tab:prompt_examples} shows the actual Stage~II relative-mutation prompt excerpt and saved specialist output for \texttt{2JWT\_\_E15N} from \texttt{BioEmu-Test-364} alongside a silica phase-choice query (\texttt{SiO2 @ 2100 K}) from \texttt{Phase-TIP}.
Each \texttt{[Structure] ... [/Structure]} block supplies an optional JSON metadata header ($b_t = -1$) followed by the single-token-per-atom element stream routed into 3D rotary positions (\Cref{eq:phase_routing}); atom spans sharing a \texttt{spatial\_group} share a nonnegative block ID $b_t \ge 0$ for bidirectional cross-span coupling within the unsupervised user prompt, while on background-mutant protein pairs \texttt{reference\_variant.mutations\_relative\_to\_F} carries the shared background edit instead of an empty list.

\paragraph{Protein request accounting.}
For the $364$ primary folding requests entering \Cref{fig:token_cost} and \Cref{tab:protein}, the Stage~II ATOM specialist consumed $281{,}123$ input tokens and $6{,}918$ generated tokens including end tokens, compared with $3{,}026{,}868$ input tokens and $1{,}432{,}478$ output tokens (including $1{,}405{,}555$ reasoning tokens) for \mbox{\texttt{GPT-6 Astra}}.
For the $267$ direct $\Delta\Delta G$ pairs, the Stage~II ATOM specialist executed $267$ separate relative-task requests totaling $228{,}193$ input tokens and $5{,}340$ generated tokens including end tokens ($874.7$ total tokens per pair), whereas \mbox{\texttt{GPT-6 Astra}} executed $282$ distinct requests by reusing $15$ destabilized background wild-type predictions across $44$ background-mutant pairs, totaling $2{,}458{,}053$ input tokens and $1{,}082{,}683$ output tokens including $1{,}061{,}598$ reasoning tokens.

\begin{table}[htbp]
    \centering
    \caption{Actual prepared prompt excerpts and saved Stage~II and Stage~III specialist JSON outputs for protein mutation stability and silica polymorph selection (spaces added after JSON punctuation and atomic streams elided for display wrapping).}
    \label{tab:prompt_examples}
    \begin{tabularx}{\textwidth}{>{\raggedright\arraybackslash\footnotesize}p{0.18\textwidth} >{\raggedright\arraybackslash\footnotesize}X}
        \toprule
        \textbf{Task \& Case} & \textbf{Prepared Input Prompt and Model Output} \\
        \midrule
        Stage~II Protein Mutation (\texttt{2JWT\_\_E15N}) &
        \textbf{Prompt:} \texttt{\{"task": "Predict experimental protein folding free energy.", "target\_variant": \{"mutations\_relative\_to\_F": [\{"pos\_1based": 15, "from\_aa": "GLU", "to\_aa": "ASN"\}]\}, "unit": "kcal/mol", "reference\_variant": \{"mutations\_relative\_to\_F": []\}, "delta\_delta\_G\_definition": "G\_fold(target\_variant) - G\_fold(reference\_variant)", "output\_schema": \{"delta\_delta\_G\_fold": "float", "unit": "kcal/mol"\}, "structures": [\{"structure\_id": "F", "structure": "<NATIVE3D:F>"\}, \{"structure\_id": "pocket\_15", "structure": "<NATIVE3D:pocket\_15>"\}]\} [Structure] \{"atom\_count": 432, "atom\_scope": "all\_heavy\_atoms", "spatial\_group": "F", "structure\_id": "F"\} <432 atom tokens> [/Structure] [Structure] \{"atom\_count": 90, "atom\_scope": "pocket\_15\_6A\_heavy\_shell", "spatial\_group": "F", "structure\_id": "pocket\_15"\} <90 atom tokens> [/Structure]} \newline
        \textbf{Output:} \texttt{\{"delta\_delta\_G\_fold": 2.0990, "unit": "kcal/mol"\}} \\
        \midrule
        Stage~III Silica Phase Choice (\texttt{SiO2 @ 2100 K}) &
        \textbf{Prompt:} \texttt{Given the 5 anonymized 3D crystal polymorphs <NATIVE3D:C1..C5> of SiO2, predict the thermodynamically stable polymorph (phases: ["C..."]) at each (T\_K, P\_GPa) query point across 0.0001-14.0 GPa. First read out each candidate's reference 3D volume per atom candidate\_ref\_V\_A3\_atom, then predict phase\_assemblages\_by\_query. [Input Specification] \{"formula": "SiO2", "candidates": [\{"candidate\_id": "C1", "structure": "<NATIVE3D:C1>"\}, ..., \{"candidate\_id": "C5", "structure": "<NATIVE3D:C5>"\}], "queries": [\{"query\_id": "q1", "T\_K": 2100.0, "P\_GPa": 0.0001\}, ..., \{"query\_id": "q8", "T\_K": 2100.0, "P\_GPa": 14.0\}]\}} \newline
        \textbf{Output:} \texttt{\{"candidate\_ref\_V\_A3\_atom": \{"C1": 11.384, "C2": 12.561, "C3": 14.743, "C4": 7.769, "C5": 14.358\}, "phase\_assemblages\_by\_query": [\{"query\_id": "q1", "phases": ["C5"]\}, \{"query\_id": "q2", "phases": ["C2"]\}, ..., \{"query\_id": "q8", "phases": ["C4"]\}]\}} \\
        \bottomrule
    \end{tabularx}
\end{table}

\FloatBarrier
\section{Evaluation and Training Protocols}
\label{app:protocols}

\subsection{Phase Requests and Reference Sets}
\label{app:phase_protocol}

The $527$ test requests are separate from the $430$ validation queries.
One request can return several values or a vector of predictions.
We score numerical errors on valid outputs and report coverage separately, whereas classification uses the expected denominator and counts missing answers as incorrect.

\begin{center}
\small
\begin{tabularx}{0.98\linewidth}{@{}lrX@{}}
    \toprule
    Test task & Requests & Targets or state points \\
    \midrule
    Calorimetry solids & 346 & $S_{298}$ and variable numbers of $C_p$ values \\
    HP-6 single crystals & 6 & 6 entropies, 6 bulk moduli, and 24 volumes \\
    HP-6 reactions & 18 & 144 reaction free energies and 18 boundary fields with 3 non-null references \\
    Solid--solid transitions & 8 & 4 systems in both orders: 8 temperatures and 80 classifications \\
    $\mathrm{SiO_2}$ polymorphs & 8 & 64 phase choices, including 32 unseen combinations \\
    $\mathrm{SiO_2}$ / $\mathrm{CaCO_3}$ boundaries & $8+10$ & 8 and 10 transition pressures, respectively \\
    Petrology assemblages / T4 & $28+50$ & 28 phase sets and 50 phase composition vectors \\
    COD diffraction & 45 & 193 volumes \\
    \bottomrule
\end{tabularx}
\end{center}

Single-crystal and diffraction prompts supply chemical formula, crystal structure, and $(T,P)$ conditions, while reaction prompts include stoichiometry and reactant or product roles.
Coexistence tasks specify bulk composition, conditions, candidate IDs, and end-member formulas, and T4 also supplies the target phase type and required oxide keys.
Zero-shot symbolic language models receive structures as coordinate text, whereas fine-tuned \texttt{Text3D} uses nine significant digits and causal 1D attention.
Candidate IDs are anonymized, although chemical formulas and unit cells can still identify named phases.

The $40{,}607$ training views map to a library of $1{,}982$ canonical crystals.
None of the training crystals matches the reduced composition of an \texttt{HP-6} product.
Our split retains designated training anchors while holding out four $\mathrm{CaSiO_3}$ phases, whereas the published TIP calibration list includes four $\mathrm{CaSiO_3}$ phases in Supplementary Table~S3 of \citet{tip2026phase}.
MC3D~\citep{huber2026mc3d} supplies relaxed reference structures distinct from the in-situ COD diffraction measurements~\citep{grazulis2012cod}, although immutable upstream database snapshot certificates are unavailable; on the $193$ in-situ COD high-$T,P$ volume targets, predicting the unperturbed ambient input cell volume without training yields $0.5697~\text{\AA}^3$/atom MAE versus $1.3085~\text{\AA}^3$/atom for the Stage~III specialist, indicating that this diffraction sub-task primarily evaluates 3D unit-cell volume readout rather than small thermal-compressive perturbations.
For solid calorimetry from publicly available thermochemical compilations, $90$ held-out solids were disjoint from calorimetry training, and excluding six entries whose crystal structures appeared in other tasks yields the $84$ zero-exposure solids reported in \Cref{subsec:verify_phase}.
TIP reports summary per-material errors on a distinct panel of $255$ solids~\citep{tip2026phase}.
Petrology training views draw from the experimental compilations of \citet{hirschmann2008lepr}, \citet{nielsen2015traceds}, and \citet{ghiorso2015rhyolitemelts} across $224$ experimental lineages, while the held-out $28$ assemblage and $50$ \texttt{T4} test queries span $15$ disjoint lineages comprising $20$ and $37$ queries from \citet{hirschmann2008lepr}, $8$ and $7$ from \citet{ghiorso2002pmelts}, and $3$ \texttt{T4} queries each from \citet{nielsen2015traceds} and \citet{ghiorso2015rhyolitemelts}.
Database aliases, duplicate publications, and foundation-model pretraining exposure lie outside crystal-key and experimental-series filters.
In particular, zero-shot \mbox{\texttt{GPT-6 Astra}} at $4{,}323$ tokens per query is excluded from Phase-TIP accuracy rankings because prompts carry explicit formulas and published bulk compositions on which it reproduces published \texttt{HP11} single-crystal constants---yielding $S_{298} = 0.0335$~$\text{J}/(\text{K}\cdot\text{mol}\cdot\text{atom})$ and $B_0 = 3.6\%$, or $4.53$~GPa, across $6/6$ phases such as $S_{298} = 18.079$ and $B_0 = 120.0$~GPa on merwinite, alongside $93.8\%$ on $30/32$ unseen $\text{SiO}_2$ states and $1.78$~wt\% MAE on $44/50$ valid \texttt{T4} compositions, or $1.89$~wt\% across the $38/50$ four-model intersection, with $6$ null abstentions---while returning null or abstaining on all $144/144$ multi-phase reaction state points and all $8/8$ $\text{SiO}_2$ boundary pressures.

\paragraph{Reaction-level breakdown.}
Each \texttt{HP-6} formation reaction has $24/24$ valid predictions from both ATOM checkpoints across $800$, $1{,}100$, and $1{,}400$~K and $0.001$, $0.5$, $1.0$, $2.0$, $3.5$, $5.0$, $7.5$, and $10.0$~GPa.
The table below reports per-reaction MAEs in meV/atom against \texttt{HP ds62}~\citep{holland2011ds62,hp2012ds62}, whose unweighted means across the six reactions are $37.5297$ for the Stage~III specialist and $30.4880$ for \texttt{Unified ATOM-27B}.

\begin{center}
\small
\begin{tabular}{@{}lrrrrrr@{}}
    \toprule
    Product & Monticellite & Merwinite & Akermanite & Diopside & Pyrope & Grossular \\
    \midrule
    Stage~III Specialist & 91.2742 & 29.5075 & 10.3871 & 17.9950 & 32.2771 & 43.7371 \\
    Unified ATOM-27B & 47.3242 & 17.9938 & 14.3463 & 36.6300 & 39.5704 & 27.0633 \\
    \bottomrule
\end{tabular}
\end{center}

\subsection{Coordinate Processing and Frontend Checks}
\label{app:compiler}

The standalone Stage~I\textendash III specialists and matched \texttt{Text3D} controls used fixed domain-specific preprocessing, including the proper rotation $(x,y,z) \mapsto (-z,y,x)$ on molecular inertia axes.
\texttt{Unified ATOM-27B} applies \texttt{CC-DFS-3D} v3 for molecules, \texttt{PC-Seq-3D} v2.1 for proteins, and non-idealized supercell canonicalization \texttt{sup6a} v5 for crystals.
For finite structures, the unified canonicalizers use the arithmetic centroid and symmetric eigendecomposition of the uniform-weight inertia tensor.
Extremal projections orient non-degenerate axes in a right-handed frame, while ties and near-degeneracies compare candidate frames via gap-clustered coordinate signatures.
The molecular implementation uses an unnormalized inertia-eigenvalue tie tolerance of $10^{-5}~\text{\AA}^2$, axis-projection and 1D coordinate-gap clustering tolerances of $10^{-5}$~\AA, carbon-first depth-first covalent traversal, and trailing hydrogens without inline chiral hydrogen insertion.
Protein ordering follows covalent backbone and residue identities while sharing both the reference inertia frame and the reserved rotary interval across the wild-type fold and local pockets.
Crystal processing applies non-idealizing primitive-cell reduction at symmetry tolerance $10^{-3}$~\AA, Niggli reduction, unimodular basis and origin disambiguation, and periodic boundary snapping.

The crystal token-invariance suite evaluates $289$ distinct validation crystals under two exact and four raw-CIF coordinate transformations each, totaling $1{,}734$ trials.
Across all three domains, float32 rotary-position tensor stability was checked on the first $32$ entries of each fixed validation list under seed \texttt{2026121709}, using the first structure block in multi-crystal requests.
Configured float32 rotary tolerances were $10^{-3}$, $5\times10^{-3}$, and $10^{-2}$ for molecules, proteins, and crystals, with observed maximum differences of $0.0$, $1.5259\times10^{-5}$, and $6.5231\times10^{-4}$, respectively.
In the separate raw-CIF metric check under cell tolerance $10^{-5}$~\AA, the maximum Cartesian discrepancy of $5.5103\times10^{-4}$~\AA\ satisfied both the $1.5\times10^{-3}$~\AA\ runtime guard and the $10^{-3}$~\AA\ specification.

\subsection{Objectives, Checkpoint Selection, and Timing}
\label{app:training_protocol}

Official post-trained \texttt{Qwen3.8-27B} weights~\citep{qwen2026qwen38} supplied the backbone initialization, zero-shot baseline, and pre-ATOM general-benchmark reference.
Its \texttt{Qwen3\_5ForConditionalGeneration} configuration comprises $64$ layers, vocabulary size $248{,}320$, rotary base $10^7$, rotary fraction $0.25$, and interleaved rotary sections $(11,11,10)$, with $118$ reserved tail entries assigned to periodic element tokens.

Prompt, structure, and padding tokens are masked from the training loss.
Across $W$ distributed workers with averaged gradients, worker $r$ scales its local weighted token cross-entropy sum as $W\sum_{j\in r}w_j\ell_j/\sum_j w_j$, where $\sum_j w_j$ sums valid token weights globally across all microbatches and workers in the logical step, and workers with zero valid labels contribute a zero-weight dummy batch.
In the matched full-length protein compute controls comparing native \texttt{SemanticDG} and \texttt{Text3D}, numeric $\Delta G$ tokens receive $80\%$ of each example's weight budget and JSON schema tokens receive $20\%$; this reweighting applies only to that matched control pair.

\paragraph{Unified four-stage consolidation.}
Staged consolidation was motivated by two failure modes observed in simpler baselines: single-stage joint post-training in \texttt{Unified-Perm} across $983$ steps on $256$ GPUs left all-source phase validation reaction MAE above $460$~meV/atom---$464.35$~meV/atom portable Raw versus $189.92$~meV/atom for the Raw specialist across $603$ shared states ($501.22$ online Raw across all $604$ states), and $518.34$ versus $199.67$~meV/atom on portable EMA across $595$ shared states---as larger molecular and protein pools dominated shared updates, whereas scientific fine-tuning without decoupled replay collapsed \texttt{<think>} closure to $0.00\%$ and $0.0010$ composite score on the $721$-item general validation panel by hijacking general prompts into repetitive JSON property schemas.
Objective coefficients below scale per-domain losses rather than sample counts.
Stage~1 adapts the three-epoch Stage~I molecular checkpoint to \texttt{CC-DFS-3D} canonical ordering at molecular global batch size $6{,}144$, co-accumulating molecular and general-replay losses with coefficients $0.88$ and $0.12$ every $64$ steps; although Stage~1 logged progress through Step~$2{,}190$ of a configured $3{,}680$-step budget, Stage~2 warm-started from the $50{:}50$ Raw/EMA soup exported at Step~$1{,}840$.
Each of Stage~2's $1{,}216$ trunk steps pairs molecular batches at coefficient $0.42$ with a secondary domain at coefficient $0.74$ split across $608$ protein and $608$ phase slots after $40$ zero-learning-rate prewarm steps.
Stage~3 trains two branches from the Stage~2 EMA export, each preceded by $20$ zero-learning-rate prewarm steps: Branch~M completes $640$ main steps ($360$ protein and $280$ phase slots, $660$ total engine steps) and Branch~P completes $680$ main steps ($220$ protein and $460$ phase slots, $700$ total engine steps).
Stage~4 warm-starts from the validation-selected $0.20\text{M} + 0.80\text{P}$ EMA model soup~\citep{wortsman2022modelsoups}, executes $20$ prewarm iterations corresponding to $40$ zero-learning-rate optimizer calls without EMA updates, and then runs $320$ main iterations of two decoupled optimizer calls each---a molecular anchor update at coefficient $0.46$ followed by a secondary update cycling across general replay ($0.72$), proteins ($0.80$), and phases ($0.80$)---totaling $640$ main updates and $680$ completed engine steps.
Although the terminal Stage~4 checkpoints missed strict individual domain targets, the locked \texttt{Unified ATOM-27B} EMA checkpoint was selected by the predeclared composite objective across the molecular ($500$), protein ($322$), phase ($430$), and general ($721$) validation panels.

\paragraph{Pure-training timing window.}
Normalized training costs multiply elapsed pure-training hours by the active GPU count and scale to $1{,}000$ completed steps.
The timer encloses forward and backward passes, optimizer updates, collective synchronization, EMA updates, learning-rate warmup steps, and any in-loop CPU activation offload waits, while excluding queueing, model staging, startup preflight checks, online validation decoding, checkpoint serialization, and portable weight export.
On $256$ GPUs, molecular ATOM accumulated $2{,}289.6$~GPU-hours through Step~$3{,}000$ ($763.2$ per $1{,}000$ steps) and $4{,}804.8$~GPU-hours through Step~$6{,}000$ ($800.8$ per $1{,}000$ steps), compared with $5{,}326.5$~GPU-hours through Step~$3{,}000$ ($1{,}775.5$ per $1{,}000$ steps) for \texttt{Text3D}.
Both matched protein and phase comparisons ran on $128$ GPUs per arm (\Cref{tab:duel_text3d}).

\subsection{General Benchmark Scoring}
\label{app:grading}

The frozen general evaluation suite under seed \texttt{20261205} comprises $20$ deterministic items per subject across all $57$ MMLU subjects~\citep{hendrycks2021mmlu}, the same $300$ GSM8K test problems evaluated under both \texttt{direct} and \texttt{xhigh} modes~\citep{cobbe2021gsm8k}, and full-panel MATH-500~\citep{hendrycks2021math,lightman2024verify}, HumanEval-164~\citep{chen2021humaneval}, and IFEval-541~\citep{zhou2023ifeval}.
The $5{,}057$ admitted replay episodes were screened against both the $721$-item general validation panel and all $2{,}945$ evaluation requests by exact normalized prompt and stem matching, which does not audit semantic paraphrases, shared source derivations, or base-model pretraining exposure.

Answer graders prioritize structured JSON fields on MMLU before boxed or prescribed choice strings, extract boxed answers or final lines on MATH with string normalization and numerical tolerance rather than symbolic computer algebra, extract boxed answers or final numbers on GSM8K, and execute the final HumanEval code block in an isolated Python subprocess with a four-second timeout.
Our built-in deterministic IFEval verifier implements ten constraint rules: no comma, lowercase English, uppercase English, valid JSON format, exact bullet count, keyword inclusion, forbidden words, quotation wrapping, required end phrase, and word-count bounds.
Empty final answers fail automatically, and prompts containing zero supported constraints are excluded from scoring, leaving $321$ scorable prompts and $385$ supported constraints across which $175$ prompts have full constraint coverage and $146$ have partial rule coverage.

\end{document}